\documentclass[a4paper,fleqn]{cas-dc}

\usepackage[authoryear]{natbib}
\usepackage{array}
\usepackage{adjustbox}
\usepackage{longtable}
\usepackage{caption}
\usepackage{xcolor}
\usepackage{booktabs}
\usepackage{microtype}
\input{glyphtounicode}
\begin{document}
\setlength{\emergencystretch}{1.5em}
\let\WriteBookmarks\relax
\renewcommand{\floatpagefraction}{0.85}
\renewcommand{\topfraction}{0.95}
\renewcommand{\bottomfraction}{0.6}
\renewcommand{\textfraction}{0.05}
\renewcommand{\dbltopfraction}{0.95}
\renewcommand{\dblfloatpagefraction}{0.85}
\setcounter{topnumber}{3}
\setcounter{dbltopnumber}{3}
\setcounter{totalnumber}{5}

\shorttitle{Reanalysis-trained post-processing of AI weather forecasts}
\shortauthors{D.H. Nguyen et~al.}

\title [mode = title]{Reanalysis-trained post-processing of AI weather forecasts: validity horizon and hybrid strategies for station heavy rainfall}

\author[1]{Dat Huu Nguyen}[orcid=0009-0005-1796-2198]
\cormark[1]
\ead{dat.nguyenhuu@phenikaa-uni.edu.vn}
\credit{Conceptualization, Methodology, Software, Validation, Formal analysis, Investigation, Data curation, Visualization, Writing -- original draft, Writing -- review \& editing, Project administration}
\affiliation[1]{organization={Applied AI Lab, Phenikaa School of Computing, Phenikaa University}, city={Duong Noi Ward, Hanoi}, country={Viet Nam}}

\author[2]{Ngoan Thi Dang}[orcid=0009-0008-3605-1084]
\ead{ngoan.thidang@phenikaa-uni.edu.vn}
\credit{Data curation, Investigation, Validation, Writing -- review \& editing}
\affiliation[2]{organization={ORLab, Phenikaa School of Computing, Phenikaa University}, city={Duong Noi Ward, Hanoi}, country={Viet Nam}}

\author[3]{Tuan Anh Bui}[orcid=0009-0004-5664-198X]
\ead{tuan.buianh@phenikaa-uni.edu.vn}
\credit{Software, Validation, Visualization, Writing -- review \& editing}
\affiliation[3]{organization={Phenikaa School of Computing, Phenikaa University}, city={Duong Noi Ward, Hanoi}, country={Viet Nam}}

\author[4]{Phong Binh Nguyen}[orcid=0009-0006-1942-8527]
\cormark[1]
\ead{nbphong@hunre.edu.vn}
\credit{Conceptualization, Methodology, Resources, Validation, Writing -- review \& editing, Supervision}
\affiliation[4]{organization={Hanoi University of Natural Resources and Environment}, city={Hanoi}, country={Viet Nam}}

\cortext[1]{Corresponding authors}

\begin{abstract}
Data-driven weather models do not provide calibrated probabilities of heavy rainfall at stations, and for a new model the forecast archive from which post-processing can be learned is short.
For daily rainfall above the station 95th percentile at 44 stations in central Viet Nam, we quantify how long perfect-prognosis post-processing (PP) trained on 21 seasons of ERA5 remains competitive with model output statistics (MOS) trained on $N$ seasons of GraphCast\_small forecasts, why it stops being competitive, and how the two can be combined.
In a pre-specified comparison on seven held-out seasons, PP matched or outperformed two-season MOS to a validity horizon of 5.5 days [90\% interval 4.1; 7.2]; the horizon stayed near 5.4 days for two to four seasons, fell to 2.9 days at six, and MOS did not significantly outperform PP at leads 1--5 even with eight seasons.
Beyond the horizon PP kept a higher resolution than two-season MOS but became overconfident; a 13-predictor PP using only the model precipitation degraded most slowly and was not significantly outperformed by two-season MOS within nine days.
Of four ways of combining the two sources, lead-dependent blending of PP and MOS quantiles was never significantly worse than either component at any archive size, on Pangu-Weather and IFS HRES as well; fine-tuning the PP network matched the precipitation-only PP up to four seasons and exceeded it at eight.
\end{abstract}

\begin{highlights}
\item Reanalysis-trained PP matches 2-season MOS to 5.5 days on GraphCast\_small forecasts
\item Beyond the horizon PP keeps resolution but loses reliability against 2-season MOS
\item Precipitation-only PP is not significantly outperformed by 2-season MOS within 9 days
\item Lead-dependent blending is never significantly worse than PP or MOS on 3 systems
\item Fine-tuning matches a precipitation-only PP up to 4 seasons and exceeds it at 8
\end{highlights}


\maketitle

\section{Introduction}
\label{sec:introduction}

Data-driven global weather models such as GraphCast \citep{lam2023graphcast} and Pangu-Weather \citep{bi2023pangu} forecast the medium-range circulation with a skill that matches or exceeds that of the operational physics-based systems \citep{benbouallegue2024rise,rasp2024weatherbench2}.
Their output is a gridded state at 0.25--1° resolution, and the user who needs the probability that tomorrow's rainfall at a given station exceeds a warning threshold still requires a statistical post-processing step \citep{vannitsem2021review}.
Two properties of the new models change that step.
First, they are trained on reanalysis, so that a statistical relationship learned from reanalysis is, by construction, close to the relationship the model has been trained to reproduce.
Second, the archive of past forecasts from which post-processing can be learned is often short: a new model or model version, a closed model accessed through an interface, or a centre without the resources to produce reforecasts comes with at most a few seasons of forecasts.

The two classical approaches to post-processing respond differently to these properties.
Model output statistics \citep[MOS;][]{glahn1972mos} learn the relationship between the forecast fields and the station observation from an archive of forecast--observation pairs; MOS corrects the systematic errors of the particular model at the particular lead time, but its training data are the forecast archive.
Perfect-prognosis post-processing \citep[PP;][]{klein1959pp,maraun2018downscaling} learns the relationship between the analysed atmospheric state and the observation from a reanalysis, which is available for decades, and applies it to the forecast fields under the assumption that the forecast is as good as the analysis; the assumption fails progressively with lead time.
The qualitative trade-off is long established: PP tends to outperform MOS at short leads and MOS at long leads \citep[and references therein]{marzban2006reanalysis}, and because PP continues to issue the sharp distributions appropriate to analysed input, it becomes overconfident as the forecast error grows \citep{wilks2019statistical}.
The question of how to combine the two has also been posed for physics-based models: the updateable MOS of \citet{wilson2002umos} blends old and new archives when a model changes, and \citet{marzban2006reanalysis} proposed training on reanalysis to obtain a post-processor with the advantages of both.
What is not known for AI models is the quantitative form of the trade-off: up to which lead time, as a function of the archive size $N$, PP trained on reanalysis remains competitive with MOS; which property of the PP model governs its degradation; and which of several ways of carrying the reanalysis knowledge into forecast-based post-processing is preferable for a given $N$.
Studies of post-processing for AI models have so far treated the two approaches separately.
Forecast-based post-processing of Pangu-Weather temperature and wind has been evaluated at Norwegian stations \citep{bremnes2024evaluation}. A diffusion generator of daily precipitation, trained to map ERA5 states to satellite--gauge precipitation and applied directly to the forecast states of GraphCast and Pangu-Weather, has been reported to have a lower error than the same generator fine-tuned on forecast states at every lead time \citep{li2026diffusion}. The latter is a perfect-prognosis result for a highly flexible model, and it raises the question under which conditions fine-tuning on forecasts helps or harms.

This study addresses these questions for daily rainfall above the station 95th percentile at 44 stations in central Viet Nam, a region where the September--December rainfall season produces some of the heaviest daily totals in Asia \citep{chen2012interannual,yokoi2008collaborative} and where warnings at lead times of five to seven days have direct value for flood preparedness.
The design rests on a single AI model for which forecast seasons could be produced at will: GraphCast\_small, run at 1° from ERA5 initial conditions for every day of fourteen August--January seasons from 2011 to 2024, so that MOS could be trained on archives of $N = 1, \dots, 8$ seasons drawn from 2016--2024 and evaluated on seven held-out seasons.
The primary comparison and its decision rules were fixed before the test seasons were scored; the hybrid methods and the sensitivity analyses that followed are reported as exploratory and were replicated on two further forecast systems, Pangu-Weather and the IFS high-resolution forecast.

The contributions of the study are the following.
\begin{itemize}
\item A validity horizon $h^*$ of reanalysis-trained post-processing relative to forecast-trained post-processing for an AI weather model, estimated with season-block confidence intervals as a function of the archive size $N$, together with the map, over lead time and archive size, of which approach is better.
\item A diagnosis of the degradation beyond $h^*$: PP retains a higher resolution than two-season MOS but loses reliability, the loss not being attributable to the random error of the forecast predictors, and its rate differing between PP models, the precipitation-only model degrading most slowly.
\item A comparison of four ways of carrying reanalysis knowledge into forecast-based post-processing (a precipitation-only PP, fine-tuning, lead-dependent blending and stacking), whose ranking changes with $N$, with lead-dependent blending never significantly worse than either component on three forecast systems.
\item A finding of operational relevance: a 13-predictor PP using only the model precipitation, which requires no forecast archive, is not significantly outperformed by two-season MOS at any lead within nine days.
\end{itemize}

Section~\ref{sec:data} describes the observations, the reanalysis and the forecast systems, Section~\ref{sec:methods} the post-processing methods, the scores and the experimental design, Section~\ref{sec:results} the results, Section~\ref{sec:discussion} the interpretation, the relation to previous work, the operational implications and the limitations, and Section~\ref{sec:conclusion} concludes.

\section{Data}
\label{sec:data}

\subsection{Station observations}
\label{sec:obs}

Daily rainfall totals of 47 synoptic stations of the Viet Nam Meteorological and Hydrological Administration between 10.5°N and 20.4°N were used (Fig.~\ref{fig:F1}a; Table~\ref{tab:A_tram}).
The quality control discarded missing-value codes, values that were not multiples of 0.1~mm (which in this archive mark in-filled station-years) and exact duplicates of a neighbouring station. It also flagged daily totals of at least 150~mm for which every station within 100~km recorded less than 20\% of the value on the same and adjacent days, and discarded a flagged value only if the ERA5 precipitation, taken as the maximum over the $5 \times 5$ points of the 0.25° grid around the station on the same and adjacent days, was also below the larger of 25~mm and 10\% of the station value.
Of the 22 values flagged in the August--January seasons, 13 were retained and nine were removed, seven in the climatological period and two in the test seasons.
Localised convective and orographic rainfall in central Viet~Nam can produce totals above 150~mm at a single station while stations 50~km away record little, and reanalysis precipitation at 0.25° smooths such events, so that the rule may remove genuine extremes and truncate the upper tail of the station distribution.
Restoring the nine values left the validity horizons at P95 unchanged (Table~\ref{tab:h}).
Three stations with fewer than ten complete seasons in the climatological period were not used, leaving 44 stations, 28 in the north-central and 16 in the south-central sub-region.
Station elevation was taken from the station files and the terrain descriptors (elevation difference to the grid cell, slope, aspect, distance to the coast) from the 90-m SRTM \citep{jarvis2008srtm}.

Thresholds were defined per station as the 90th, 95th and 99th percentiles of daily rainfall over all days of the August--January seasons 1995--2015, so that the P95 event has a climatological frequency of about 5\% of station-days. On the 44 stations the P95 ranges from 20 to 92~mm (Table~\ref{tab:A_tram}), which is heavy rather than extreme rainfall in the operational classification; the P99 results, which are also the most exposed to a truncation of the upper tail by the quality control, are reported as descriptive.
The station day was aligned with the model day by comparing four candidate 24-h windows against the ERA5 precipitation of the nearest grid cell over the climatological period; the window ending at 12~UTC (19:00 local time), which corresponds to the national observing practice, gave the highest median correlation (0.69 against 0.63 for the next candidate) and was adopted.

\subsection{Reanalysis}
\label{sec:era5}

ERA5 \citep{hersbach2020era5} 6-hourly fields of specific humidity, zonal and meridional wind at 1000, 925, 850, 700, 500 and 300~hPa, vertical velocity at 700~hPa, mean sea-level pressure and total precipitation were retrieved for 8.5--21.5°N, 101.5--111.5°E on a 0.25° grid and conservatively coarsened to 1° (and, for the cross-system validation, 1.5°) so that PP could be trained on the same grid as each forecast system.
The seasons 1995--2015 (21 seasons) were used to train and validate PP and to define the climatologies; this period precedes every test season and lies within the training period of GraphCast\_small, so that the forecast model and the PP model have seen the same years of reanalysis.

\subsection{Forecast systems}
\label{sec:forecasts}

\begin{figure*}[pos=tbp]
\centering
\includegraphics[width=\linewidth]{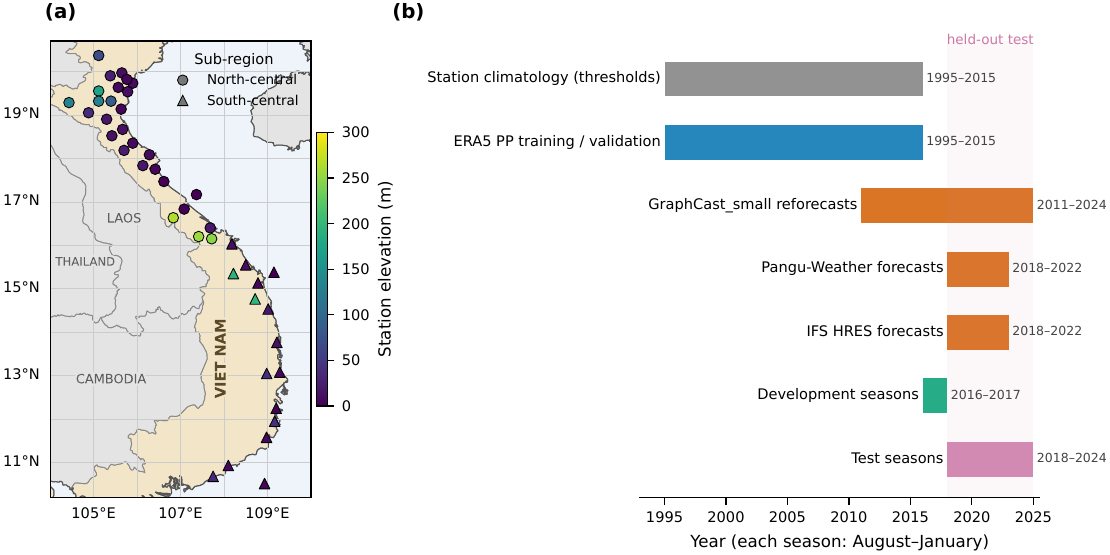}
\caption{(a) The 44 stations used, coloured by elevation, with marker shape giving the sub-region; the grey lines are the 1° grid of GraphCast\_small. (b) Periods covered by each data source. All seasons run from August to January; the test seasons 2018--2024 (shaded) were held out from PP training and from every model-selection decision, and the MOS archive of each test season was drawn from the other seasons (Section~\ref{sec:mos}).}
\label{fig:F1}
\end{figure*}

Three forecast systems were used (Table~\ref{tab:T1}; Fig.~\ref{fig:F1}b).
GraphCast\_small \citep{lam2023graphcast}, the 1°, 13-level version of GraphCast trained on ERA5 1979--2015, was run locally from ERA5 initial conditions at 00~UTC on every day from 24 July to 30 January of the seasons 2011--2024, each run extending to 228~h.
Lead $k$ (days) denotes the 24-h window from $12 + 24(k-1)$ to $36 + 24(k-1)$~h after initialisation, which coincides with the station day; leads 1--9 were evaluated.
The seasons 2016--2017 served as development seasons and 2018--2024 as test seasons, the last of which ends on 31 December 2024 with the station record, so that the test set comprises 1250 days from 2 August to 31 January; the seasons 2011--2015, which fall inside the training period of the model, were used only to test whether such reforecasts can train MOS (Section~\ref{sec:res-e5}).
Pangu-Weather \citep{bi2023pangu} and the IFS high-resolution forecast (HRES) were taken from WeatherBench~2 \citep{rasp2024weatherbench2} on its 1.5° equiangular grid for the 00~UTC initialisations of the seasons 2018--2022; a Pangu-Weather run initialised from HRES analyses instead of ERA5 was available for 2020--2022 and was used to quantify the effect of the initial condition.

\begin{table*}[pos=tbp]\centering
\small
\caption{Forecast systems used in this study. Seasons run from August to January; the number of seasons in parentheses is the number with station observations available for scoring.}\label{tab:T1}
\begin{tabular}{llll}\toprule
System & Grid & Seasons & Role \\ \midrule
GraphCast\_small, ERA5-initialised & 1° & 2011--2024 (14) & Main system; MOS archives of $N = 1$--8 seasons \\
Pangu-Weather, ERA5-initialised & 1.5° & 2018--2022 (5) & Cross-system validation; no model precipitation \\
IFS HRES & 1.5° & 2018--2022 (5) & Cross-system validation; physics-based reference \\
Pangu-Weather, HRES-initialised & 1.5° & 2020--2022 (3) & Effect of the initial condition \\
\bottomrule\end{tabular}
\par\vspace{2pt}{\footnotesize GraphCast\_small forecasts were produced for this study; the other systems were taken from WeatherBench~2 \citep{rasp2024weatherbench2}. Pangu-Weather and HRES lack the first 30 days of the 2022 season in the archive.}
\end{table*}

\subsection{Synoptic mechanism labels}
\label{sec:mechanisms}

For the stratified analysis each station-day was labelled by the presence of a tropical cyclone, defined from IBTrACS \citep{knapp2010ibtracs} as a cyclone centre within 500~km of the station on the same day, and of a cold surge, defined following \citet{chang2005synoptic} as an ERA5 925-hPa meridional wind below $-8$~m~s$^{-1}$ averaged over 15°N, 110--117.5°E.
Sensitivity to the cyclone radius (300 and 700~km) is reported in the last two blocks of Table~\ref{tab:C_e8}.

\section{Methods}
\label{sec:methods}

\subsection{Problem statement}
\label{sec:problem}

For station $s$, day $d$ and lead $k$, every method produces a predictive distribution of the daily rainfall $Y_{s,d}$, represented by its 200 equally spaced quantiles ($\tau = 0.0025, 0.0075, \dots, 0.9975$), from a vector of predictors $\mathbf{x}$ (Fig.~\ref{fig:F2}a).
PP learns the map $\mathbf{x} \mapsto Y$ with $\mathbf{x}$ taken from ERA5 and applies it with $\mathbf{x}$ taken from the forecast; MOS learns the map with $\mathbf{x}$ taken from an archive of $N$ past forecast seasons.

\subsection{Predictors}
\label{sec:predictors}

The fields of each gridded source, for ERA5 after the coarsening of Section~\ref{sec:era5}, were interpolated bilinearly to a common 0.25° grid, on which nine derived fields were computed: integrated vapour transport (IVT) and its zonal and meridional components, total column water vapour, the upslope wind (the 850-hPa wind projected on the gradient of the ERA5 orography smoothed with a Gaussian filter of one grid length), the 850-hPa moisture-flux convergence, the IVT convergence, the 700-hPa vertical velocity and the mean sea-level pressure. The vertical integrals use the six pressure levels, and the 700-hPa level replaces 850~hPa where the terrain masks it.
Since the interpolation adds no information, the fields retain the effective resolution of their source, 1° for GraphCast\_small and 1.5° for the other systems; at these resolutions the upslope wind varies in time with the synoptic-scale low-level flow directed against the terrain rather than with terrain-induced circulations, which the grids do not resolve.
Each field was sampled at the grid point nearest to the station and as the mean and the maximum of the $5 \times 5$ points around it, which span 1° (about 110~km). Each of these was aggregated to the daily mean and the daily maximum of the four 6-h values in the station day, giving 54 dynamical predictors. The sea-level pressure was added a second time as the anomaly from its daily climatology before standardisation (6 predictors), and the precipitation as the daily total at the nearest point and the mean and maximum over the $5 \times 5$ points (3 predictors, log-transformed).
The ERA5 precipitation is not an analysed field but the short-range forecast of the assimilating model, so that a PP trained on it learns the relationship between the precipitation of that model and the station observation; GraphCast\_small is trained to reproduce the same field.
Eight station descriptors (latitude, longitude, elevation, elevation difference to the grid cell, slope, sine and cosine of aspect, distance to the coast) and the sine and cosine of the day of year complete the vector.
Four predictor sets were used (Table~\ref{tab:B_g6}): the full set (73 predictors), the dynamical set without precipitation (70), the common set without precipitation and without vertical velocity, which is not available from Pangu-Weather (64), and the precipitation-only set (13).
All predictors were standardised by the station and day-of-year climatology of ERA5 1995--2015 (mean and standard deviation in a $\pm 30$-day window), the same transformation being applied to the forecast fields.

\subsection{Distribution model and estimation}
\label{sec:egpd}

The predictive distribution is a mixture of a point mass $p_0$ at zero (rainfall below 0.1~mm) and the extended generalised Pareto distribution of \citet{naveau2016egpd} with scale $\sigma$, lower-tail shape $\kappa$ and upper-tail shape $\xi$, which represents the full range from light rain to extremes without a threshold \citep{taillardat2019egpd}.
A model maps the standardised predictors $\mathbf{x}$ and the station index to $(p_0, \sigma, \kappa)$; $\xi$ is a station-specific constant bounded above by 0.5, because the upper-tail shape is weakly identified from daily data and letting it depend on the predictors pushed it to the bound.
Two model classes were used with identical output layers: a linear model (GLM) with a separate coefficient vector per station, and a neural network (MLP) with an 8-dimensional station embedding concatenated with $\mathbf{x}$ and two hidden layers of 64 rectified units.
Parameters were estimated by minimising the negative log-likelihood with Adam \citep{kingma2015adam} (Table~\ref{tab:T2}), with early stopping on the threshold-weighted score of a validation set; five seeds were trained and their 200 quantiles averaged, which is the quantile-averaging combination used throughout.

\begin{table*}[pos=tbp]\centering
\small
\caption{Configuration of the statistical models. The same training routine serves PP, MOS (GLM and MLP) and fine-tuning.}\label{tab:T2}
\begin{tabular}{@{}p{0.16\linewidth}p{0.33\linewidth}@{\hspace{1.2em}}p{0.15\linewidth}p{0.28\linewidth}@{}}\toprule
\multicolumn{2}{@{}l}{\textit{Distribution and models}} & \multicolumn{2}{l@{}}{\textit{Training}} \\ \cmidrule(r){1-2}\cmidrule(l){3-4}
Predictive distribution & Point mass at 0 + extended GPD \citep{naveau2016egpd}; $\xi$ per station, $\le 0.5$; 200 quantiles & Optimiser & Adam, learning rate $10^{-3}$ ($3\times10^{-4}$ for fine-tuning), weight decay $10^{-4}$, batch 4096, gradient norm clipped at 10 \\
GLM & Per-station linear map of $\mathbf{x}$ to $(p_0, \sigma, \kappa)$ & Early stopping & twCRPS (P95) on the validation set; patience 15 epochs (10 inside nested selection); at most 300 epochs \\
MLP & Station embedding (8) $\oplus$ $\mathbf{x}$ $\to$ 64 $\to$ 64 $\to$ 3, ReLU & Seeds & 5 per model; quantiles averaged across seeds \\
CSGD & Per-lead regression of the forecast precipitation on the station climatology \citep{scheuerer2015csgd}, maximum likelihood & PP data & ERA5 seasons 1995--2015, August--January; validation seasons held out by block \\
\addlinespace
\multicolumn{2}{@{}l}{\textit{Archives, selection and combination}} & \multicolumn{2}{l@{}}{\textit{Inference}} \\ \cmidrule(r){1-2}\cmidrule(l){3-4}
MOS archives & $N \in \{1, \dots, 8\}$ seasons drawn from 2016--2024 excluding the test season; 5 (confirmatory) or 10 (archive-size curve) random combinations per $N$ and test season & Bootstrap & Season-block resampling of rain episodes and 7-day blocks; 2000 resamples; 90\% percentile intervals \\
MOS selection & Nested leave-one-season-out validation inside the archive (20\% of blocks when $N = 1$) among GLM, MLP and CSGD & Multiple comparisons & Holm procedure within each pre-specified family \\
Blending grid & $w_k \in \{0, 0.1, \dots, 1\}$ per lead, chosen on the nested validation of the archive & Validity horizon & First lead with $\Delta_k > 0$ on two consecutive leads, linearly interpolated; censored at 1 and $>$9 \\
\bottomrule\end{tabular}
\end{table*}

\subsection{Perfect-prognosis models}
\label{sec:pp}

PP models were trained on the ERA5 predictors and the station observations of the 21 seasons 1995--2015, separately for each grid (1° for GraphCast\_small, 1.5° for the other systems), each predictor set and each model class.
Unless stated otherwise, PP denotes the neural model with the full predictor set, which had the best validation score on ERA5 (threshold-weighted skill 0.26 at P95 relative to climatology at both 0.25° and 1°).
Two variants were pre-specified to diagnose why PP degrades with lead time.
PP-$\sigma$ represents the uncertainty of the forecast predictors by a mixture: for each forecast, the residuals (ERA5 minus forecast) of the 50 most similar days of the development archive, selected on the five most important predictors, are centred and 20 of them are added to the dynamical predictors, and the 20 resulting distributions are averaged.
PP-adapt represents a shift of the predictor distribution by mapping, per lead and station, each dynamical predictor from the quantiles of the forecast archive to the quantiles of ERA5 in a $\pm 30$-day window; PP-$\sigma$a applies both.

\subsection{Model-output-statistics models}
\label{sec:mos}

MOS was trained on the forecast predictors and the station observations of $N$ seasons.
For each test season, archives of $N$ seasons were drawn at random from the other eight seasons 2016--2024, so that an archive may contain seasons later than the test season; this is the reforecast setting, whose validity for seasons inside the model training period is tested in Section~\ref{sec:res-e5}.
Each analysis drew its own archives and used its own training seeds (five archives per season in the primary comparison and in the hybrid comparison, ten in the archive-size curve), so that every MOS result is paired with the PP and hybrid results of the same analysis; the MOS-sel scores therefore differ slightly between analyses (by up to 0.09~mm at lead 1 for $N = 2$), and the primary comparison is the reference for the headline numbers.
Three model families were candidates: the GLM and the MLP of Section~\ref{sec:egpd}, trained on the full predictor set with the scaled lead time as an additional input, and the censored, shifted gamma distribution \citep[CSGD;][]{scheuerer2015csgd} regressed per lead on the forecast precipitation and the station climatology, which is a strong parametric reference for small archives.
MOS-sel denotes the family selected by nested validation inside the archive (leave-one-season-out, at most four folds; 20\% of blocks when $N = 1$), the neural networks being early-stopped on a further held-out fifth of the training blocks so that the validation score is unbiased.
MOS (MLP) and CSGD denote the single families and are reported to separate the effect of model selection from that of the archive size.
Three simpler references were also scored: the climatological distribution of the station ($\pm 15$-day window, 1995--2015); the raw model precipitation at the nearest grid point as a deterministic forecast; and quantile mapping of the model precipitation, with the forecast distribution estimated per lead and station from the $N$-season archive ($N = 2$) and the target distribution being the station climatology, also deterministic.

\subsection{Carrying reanalysis knowledge into forecast-based post-processing}
\label{sec:hybrid}

\begin{figure*}[pos=tbp]
\centering
\begin{minipage}[t]{0.60\linewidth}\vspace{0pt}
{\bfseries\sffamily (a)}\\[2pt]
\includegraphics[width=\linewidth]{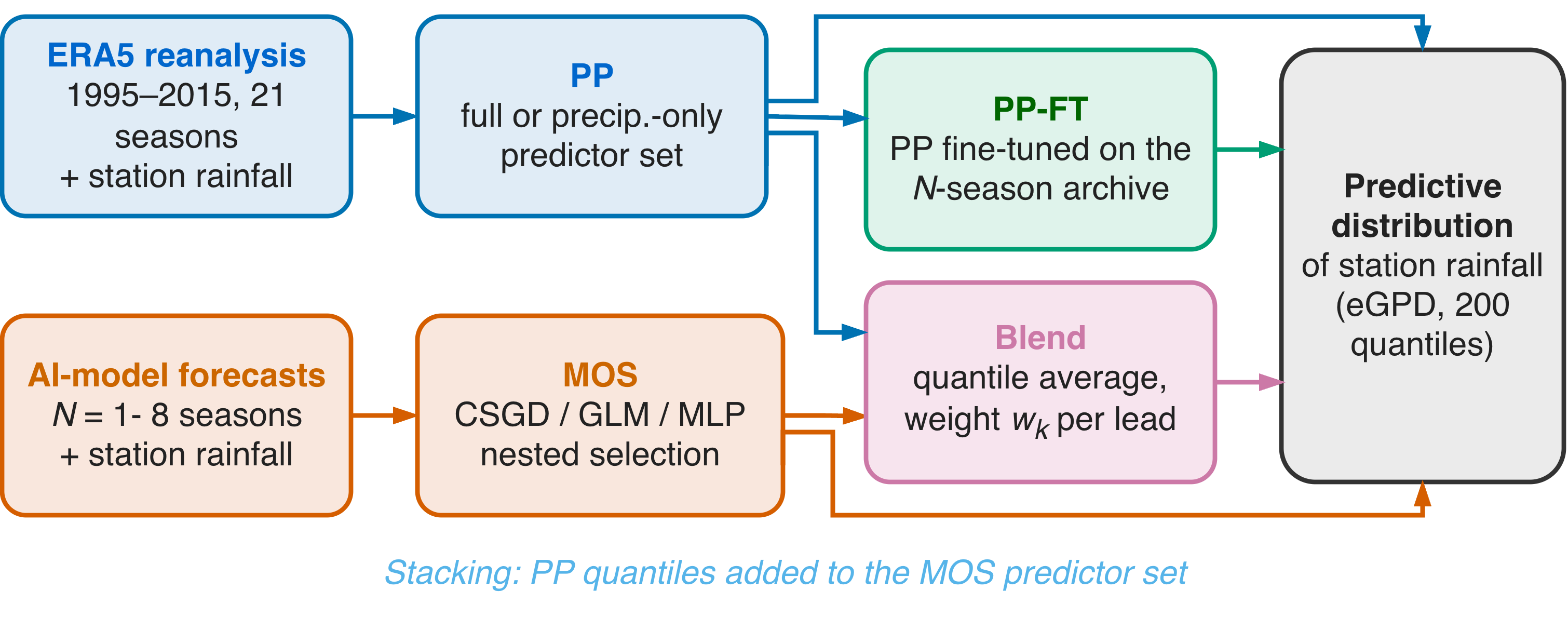}
\end{minipage}\hfill
\begin{minipage}[t]{0.37\linewidth}\vspace{0pt}
\includegraphics[width=\linewidth]{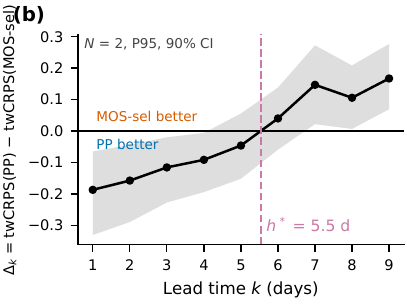}
\end{minipage}
\caption{(a) Data sources, models and the four ways of carrying reanalysis knowledge into forecast-based post-processing; every method outputs the same 200-quantile representation of the station rainfall distribution. (b) Definition of the validity horizon $h^*$ on the score difference $\Delta_k$ between PP and MOS-sel; the curve shown is the observed $\Delta_k$ for $N = 2$ at the P95 threshold with its 90\% season-block interval.}
\label{fig:F2}
\end{figure*}

Four ways of using both the reanalysis record and the forecast archive were compared (Fig.~\ref{fig:F2}a).
\begin{enumerate}
\item \emph{Precipitation-only PP.} PP trained on the precipitation-only predictor set (13 predictors: the three precipitation predictors and the ten station and seasonal descriptors). It uses no forecast archive; because its predictors are the precipitation of the reanalysis model, it is equivalent to a MOS trained on 21 seasons of that model's output and transferred to the AI model. It is included because it emerged, in the predictor-set sensitivity analysis, as the PP variant that degrades most slowly with lead time.
\item \emph{Fine-tuning (PP-FT).} The five PP networks, with the scaled lead time appended as an input initialised at zero weight, are trained further on the $N$-season archive with a reduced learning rate and early stopping on the nested validation; if no epoch improves the validation score, the PP weights are kept unchanged, so that fine-tuning cannot be worse than PP on the validation data.
\item \emph{Lead-dependent blending (Blend).} The predictive quantiles are the convex combination $w_k\,q_{\mathrm{PP}} + (1 - w_k)\,q_{\mathrm{MOS\text{-}sel}}$, with one weight per lead selected on the nested validation of the archive.
\item \emph{Stacking.} Three PP quantiles (the median, the 90th and the 95th percentiles) are added to the MOS predictor set and MOS-sel is trained and selected as before.
\end{enumerate}
PP-FT and Blend use the same archives, folds and seeds as MOS-sel, so that every comparison is paired.

\subsection{Scores, validity horizon and inference}
\label{sec:scores}

The main score is the threshold-weighted continuous ranked probability score \citep[twCRPS;][]{gneiting2011twcrps} with the indicator weight above the station threshold $t$, computed from the 200 quantiles,
\begin{equation}
\mathrm{twCRPS}_t(F, y) = \int_t^{\infty} \bigl(F(z) - \mathbf{1}\{y \le z\}\bigr)^2\,\mathrm{d}z ,
\end{equation}
which is proper and concentrates the evaluation on the tail \citep{gneiting2007proper,lerch2017dilemma}; the integral is evaluated from the 200 quantiles, so that the predictive mass above the 99.75th percentile is not scored, an approximation that affects all methods alike.
Scores are averaged over the 44 stations and the test seasons; the skill score is $1 - \mathrm{twCRPS}/\mathrm{twCRPS}_{\mathrm{clim}}$.
For a method A and a reference B the lead-wise difference is $\Delta_k = \overline{\mathrm{twCRPS}}_k(\mathrm{A}) - \overline{\mathrm{twCRPS}}_k(\mathrm{B})$, negative values favouring A.

The validity horizon $h^*$ of PP relative to MOS is the lead time at which $\Delta_k$ crosses zero (Fig.~\ref{fig:F2}b). With $k_0$ the first lead at which $\Delta_{k_0} > 0$ and $\Delta_{k_0 + 1} > 0$, $h^*$ is obtained by linear interpolation between $k_0 - 1$ and $k_0$. It is left-censored at 1 when $\Delta_1 > 0$ and right-censored when no crossing occurs within leads 1--9, in which case it is reported as $>$9 and set to 10 in the bootstrap distribution; a crossing at lead 9, which cannot be confirmed by a second lead, is also right-censored. Censoring can therefore only lengthen the reported horizon, that is, it favours PP.
Where the two curves run close together, $h^*$ is sensitive to small differences, and every estimate is therefore reported with its bootstrap median and the share of censored resamples.
Uncertainty was quantified by a season-block bootstrap. The station-days of each test season were grouped into rain episodes (consecutive days with at least one station above 100~mm) and 7-day blocks outside episodes. Blocks were resampled with replacement within each season, the MOS archive was re-drawn among the available combinations in each resample, and 2000 resamples gave 90\% percentile intervals of every score difference and of $h^*$. The same block weights were used for every method, so that intervals of differences are paired.
Because the seven test seasons are not resampled, these intervals are conditional on the observed seasons; the variability between seasons is quantified separately by a leave-one-season-out jackknife of $h^*$, whose standard error is reported alongside the bootstrap interval.
Where a family of comparisons is tested, the Holm procedure \citep{holm1979simple} controls the family-wise error rate; the confirmatory hypotheses and their decision rules are listed in Table~\ref{tab:T3}.
A Diebold--Mariano test \citep{diebold1995comparing} on the daily score differences, with a heteroskedasticity- and autocorrelation-consistent variance at lag 7, was applied to the primary comparison as a further check.

Probability forecasts of the exceedance event were evaluated by the Brier score and its reliability--resolution--uncertainty decomposition \citep{murphy1973decomposition} and by reliability diagrams; the central 90\% predictive interval was evaluated by its coverage.
For the case study the warning value was summarised by the area under the ROC curve and by the relative economic value \citep{richardson2000value} for cost--loss ratios between 0.05 and 0.5, maximised over the probability threshold.

\subsection{Experimental design}
\label{sec:design}

The analysis proceeded in the order of Table~\ref{tab:T3}, which gives the status of each analysis and its decision rule.
A power analysis on the development seasons chose the evaluation season (August--January) and the primary threshold (P95), at which a difference of 0.17~mm in twCRPS at lead 7 was detectable with the seven test seasons.
The primary comparison, its decision rules and the code were fixed before the test seasons were scored; the pre-specified adequacy criteria required a median $h^* \ge 3$ days with fewer than 20\% right-censored resamples, PP better than the raw and quantile-mapped precipitation at leads 1--2, and an interval width of PP-$\sigma$ increasing with lead time.
The analyses formulated after the confirmatory results were known are reported as exploratory; the replication hypothesis, specified after the hybrid methods had been designed on GraphCast\_small and before the Pangu-Weather and HRES data were scored, tests them on two further systems over the same test period and stations.

\begin{table*}[pos=tbp]\centering
\footnotesize
\caption{Analyses of this study in chronological order of specification, with their status and decision rules. All scores are twCRPS at P95 on the test seasons unless stated; intervals are 90\% season-block bootstrap intervals.}\label{tab:T3}
\begin{tabular}{@{}p{0.20\linewidth}p{0.11\linewidth}p{0.13\linewidth}p{0.48\linewidth}@{}}\toprule
Analysis & Status & System, $N$ & Question and decision rule \\ \midrule
Lead-time comparison (Section~\ref{sec:res-h}) & Confirmatory, pre-specified & GraphCast\_small; 1, 2, 8 & $h^*$ of PP vs.\ MOS-sel; median $h^* \ge 3$ d with $<20\%$ right-censored resamples; adequacy criteria as in Section~\ref{sec:design} \\
Archive-size dependence (Section~\ref{sec:res-h}) & Confirmatory & GraphCast\_small; 1--8 & slope of $h^*$ on $\log N$ has a 90\% interval below zero \\
Error decomposition (Section~\ref{sec:res-mech}) & Confirmatory & GraphCast\_small; 2 & predictor uncertainty accounts for $\ge 50\%$ of $\Delta_k$ at leads with $\Delta_k > 0$; PP-$\sigma$a has a longer $h^*$ than PP \\
Training-period reforecasts (Section~\ref{sec:res-e5}) & Pre-specified & GraphCast\_small; 2, 4, 5 & MOS-sel trained on 2011--2015 vs.\ on seasons outside the model training period; two-sided bootstrap $p$, Holm over three $N$ at 0.10 \\
Hybrid methods (Section~\ref{sec:res-hybrid}) & Exploratory & GraphCast\_small; 1, 2, 4, 8 & Is PP-FT or Blend significantly worse than PP or MOS-sel at any $(N, k)$? Paired intervals \\
Replication on other systems (Section~\ref{sec:res-e2}) & Confirmatory, specified after the hybrid design & Pangu, HRES; 1, 2, 4 & at $N = 2$, a hybrid beats both PP and MOS-sel on the lead average on both systems, Holm over the two hybrids at 0.05 \\
Stacking; predictor-set and model-class sensitivity (Sections~\ref{sec:res-hybrid}, \ref{sec:res-mech}) & Exploratory & GraphCast\_small; 2, 8 & Paired intervals; descriptive \\
Regional and mechanism strata; station analysis; 2020 case (Section~\ref{sec:res-space}) & Exploratory & GraphCast\_small; 2, 8 & Descriptive \\
\bottomrule\end{tabular}
\end{table*}

\section{Results}
\label{sec:results}

\subsection{Validity horizon of reanalysis-trained post-processing}
\label{sec:res-h}

\begin{figure*}[pos=tbp]
\centering
\includegraphics[width=\linewidth]{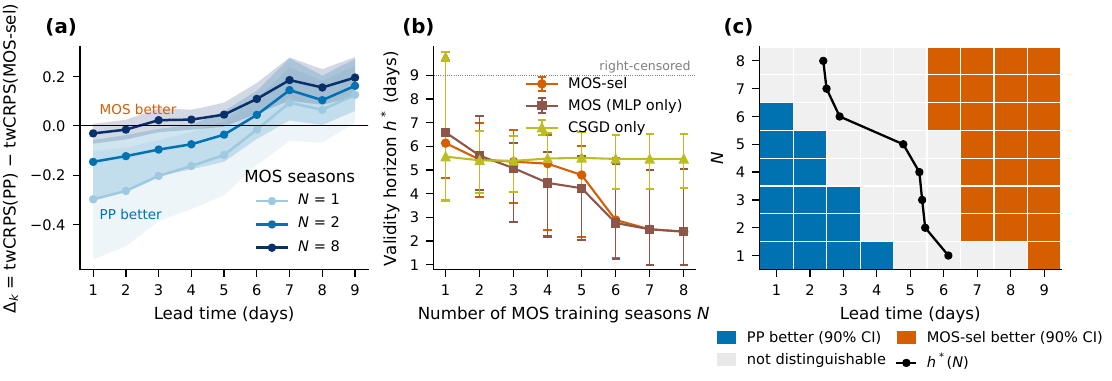}
\caption{Validity horizon of PP relative to MOS-sel on GraphCast\_small (P95, test seasons 2018--2024; archive-size curve with ten archives per season). (a) Lead-wise score difference $\Delta_k$ for archives of 1, 2 and 8 seasons, with 90\% season-block intervals; the curve for $N = 2$ differs from Fig.~\ref{fig:F2}b, which shows the primary comparison with its own archive draw (Section~\ref{sec:mos}). (b) $h^*$ as a function of the archive size $N$ for MOS-sel, for the neural MOS alone and for CSGD alone; arrows at the top mark right-censored resamples. (c) Leads and archive sizes at which PP (blue) or MOS-sel (orange) is better with 90\% confidence; grey cells are not distinguishable; the line is $h^*(N)$.}
\label{fig:F3}
\end{figure*}

In the primary comparison, with two-season archives, PP was better than MOS-sel with 90\% confidence at leads 1--4 and worse at leads 7--9, and the validity horizon was $h^* = 5.5$ days [4.1; 7.2], with a bootstrap median of 5.5 days, 3.9\% of the resamples right-censored and a jackknife standard error over seasons of 0.9 days (Fig.~\ref{fig:F3}a; Tables~\ref{tab:h} and \ref{tab:B_e1}).
PP outperformed the raw model precipitation and its quantile mapping at leads 1--2 by 0.6 and 2.4~mm, and the interval width of PP-$\sigma$ rose from 1.04 times that of PP at lead 1 to 1.24 at lead 9, so that the pre-specified adequacy criteria were met.
The horizon lies in a range of low skill: relative to climatology, the twCRPS skill of PP at P95 was 0.11 at lead 5, 0.06 at lead 6 and 0.00 at lead 7, and at lead 9 PP was worse than climatology ($-0.03$) whereas MOS-sel with two seasons retained a skill of 0.03 (Table~\ref{tab:B_e1}).
With a single season of forecasts MOS-sel outperformed PP only at lead 9 ($h^* = 5.9$ [4.9; $>$9]); with eight seasons it outperformed PP from lead 6 ($h^* = 2.3$ [1.0; 5.0]) and PP retained an advantage at leads 1--2 that was not significant.
The Diebold--Mariano test on daily score differences gave the same picture for the PP advantage (Holm-adjusted $p < 0.10$ at leads 1--3 for $N = 2$ and at leads 6--9 against PP for $N = 8$); the MOS advantage at leads 7--9 for $N = 2$, significant under the block bootstrap, was marginal under this test ($p = 0.11$--0.27 after adjustment; Table~\ref{tab:C_dm}).
Omitting any single test season moved $h^*$ for $N = 2$ between 4.8 and 5.9 days; the lowest value arose when the 2020 season, which contained the largest floods of the period, was omitted (Table~\ref{tab:C_jack}).
The P90 threshold gave the same horizons within 0.3 days (Table~\ref{tab:h}).

\begin{table*}[pos=tbp]\centering
\footnotesize
\caption{Validity horizon $h^*$ of PP (full predictor set, neural) relative to MOS trained on $N$ seasons of GraphCast\_small forecasts, for three MOS variants and three thresholds (test seasons 2018--2024).}\label{tab:h}
\begin{tabular}{rrlllll}\toprule
$N$ & Archives & MOS-sel, P95 & MOS (MLP), P95 & CSGD, P95 & MOS-sel, P90 & MOS-sel, P99 \\ \midrule
1 & 8 & 6.1 [4.7; $>$9] & 6.6 [5.4; $>$9] & 5.6 [3.7; $>$9] & 6.4 [5.1; $>$9] & 4.4 [1.0; 6.1] \\
2 & 10 & 5.4 [3.9; 7.0] & 5.6 [4.2; 7.3] & 5.4 [4.0; 6.7] & 5.7 [4.4; 7.2] & 2.4 [1.0; 5.7] \\
3 & 10 & 5.4 [3.6; 6.7] & 5.1 [2.8; 6.1] & 5.4 [4.1; 6.4] & 5.6 [4.3; 6.7] & 2.3 [1.0; 5.6] \\
4 & 10 & 5.3 [2.5; 6.5] & 4.5 [2.2; 5.8] & 5.5 [4.3; 6.5] & 5.3 [2.6; 6.4] & 2.6 [1.0; 6.0] \\
5 & 10 & 4.8 [2.2; 6.0] & 4.2 [2.0; 5.6] & 5.5 [4.3; 6.6] & 4.6 [2.4; 5.8] & 2.3 [1.0; 5.8] \\
6 & 10 & 2.9 [1.3; 5.5] & 2.8 [1.2; 5.2] & 5.5 [4.2; 6.5] & 3.0 [1.1; 5.3] & 1.9 [1.0; 5.1] \\
7 & 8 & 2.5 [1.0; 5.0] & 2.5 [1.0; 5.0] & 5.5 [4.2; 6.5] & 2.4 [1.0; 4.4] & 1.3 [1.0; 3.0] \\
8 & 1 & 2.4 [1.0; 5.0] & 2.4 [1.0; 5.0] & 5.5 [4.3; 6.5] & 2.3 [1.0; 4.3] & 1.2 [1.0; 2.9] \\
\bottomrule\end{tabular}
\par\vspace{2pt}{\footnotesize Values are point estimates with 90\% season-block bootstrap intervals; $>$9 marks right-censoring (no crossing within the 9-day range). Archives: number of distinct $N$-season training archives per test season (all available combinations when fewer than 10). The pre-specified confirmatory estimate from the primary comparison (five archives per season, $N$ = 2, P95) is 5.5 [4.1; 7.2] with 3.9\% right-censored resamples; its leave-one-season-out jackknife standard error is 0.9 d (0.6 d for $N$ = 1, 1.1 d for $N$ = 8; Table~\ref{tab:C_jack}). The bootstrap intervals are conditional on the seven test seasons. Regression of $h^*$ on $\log N$ (MOS-sel, P95): slope -1.85 d per log-unit, 90\% interval [-3.32; -0.83], i.e. -1.28 d per doubling of $N$. Restoring the nine extreme values removed by the quality control leaves every P95 point estimate unchanged.}
\end{table*}

The horizon shortened with the archive size, but not smoothly (Fig.~\ref{fig:F3}b; Table~\ref{tab:h}).
In the archive-size curve, with ten archives per season, $h^*$ stayed between 5.3 and 5.4 days for $N = 2$--4, fell to 4.8 days at $N = 5$ and to 2.9 days at $N = 6$, and reached 2.4 days at $N = 8$.
Fitting $h^*$ to $\log N$ in each bootstrap resample gave a slope of $-1.85$ days per log-unit [$-3.32$; $-0.83$], which confirms the pre-specified hypothesis of a negative slope; the fitted line, however, does not describe the shape of the curve, which is a step rather than a slope.
The step is the envelope of two learning curves.
CSGD, with four parameters per lead, reached its asymptote at $N = 2$ ($h^* = 5.4$--5.5 days for every $N \ge 2$), whereas the neural MOS improved steadily, from 6.6 days at $N = 1$ to 2.8 days at $N = 6$. The nested selection switched from CSGD to the network between $N = 3$ and $N = 5$: CSGD was selected in 61 of 70 archives at $N = 2$, the network in 44 of 70 at $N = 4$ and in 66 of 70 at $N = 5$ (Table~\ref{tab:C_chonmos}).
The map over lead time and archive size (Fig.~\ref{fig:F3}c; Table~\ref{tab:B_e4}) summarises the result for practical use: pooled over the 44 stations, MOS-sel did not outperform PP with 90\% confidence at leads 1--5 for any archive size up to eight seasons; at lead 6 it required six seasons, at leads 7--8 two seasons and at lead 9 one season. In this draw PP was better with 90\% confidence at leads 1--3 for $N = 2$; the lead-4 advantage of the primary comparison (Table~\ref{tab:C_e3}) was not reproduced.
At the P99 threshold the horizons were shorter (2.4 days [1.0; 5.7] at $N = 2$) and the dependence on $N$ was not confirmed (slope interval [$-2.26$; $+0.01$]).

\subsection{Why reanalysis-trained post-processing degrades}
\label{sec:res-mech}

Three analyses characterise the degradation.
First, the share of the PP--MOS gap attributable to the random error of the forecast predictors was small.
At $N = 2$ the uncertainty component $G_{\mathrm{unc}}$, the improvement obtained by PP-$\sigma$, was significant from lead 3 but amounted to 0.03--0.04~mm at leads 7--9, that is, 23--31\% of $\Delta_k$, with intervals too wide to decide the pre-specified hypothesis that predictor uncertainty accounts for at least half of the gap (Table~\ref{tab:C_e3}).
The adaptation of the predictor distribution, PP-adapt, made every score worse, including at lead 1 where the predictor distributions of forecast and analysis are closest (2.23 against 2.17~mm); its $h^*$ was 5.1 days against 5.5 for PP at $N = 2$, so that the pre-specified hypothesis that the adaptation extends the horizon was rejected (Table~\ref{tab:C_bienthe}).
The failure of this remedy therefore reflects the estimation noise of a per-station, per-lead quantile mapping as much as the absence of a distribution shift, and the decomposition leaves the larger part of the gap unexplained by random error without identifying its source.

\begin{figure*}[pos=tbp]
\centering
\includegraphics[width=\linewidth]{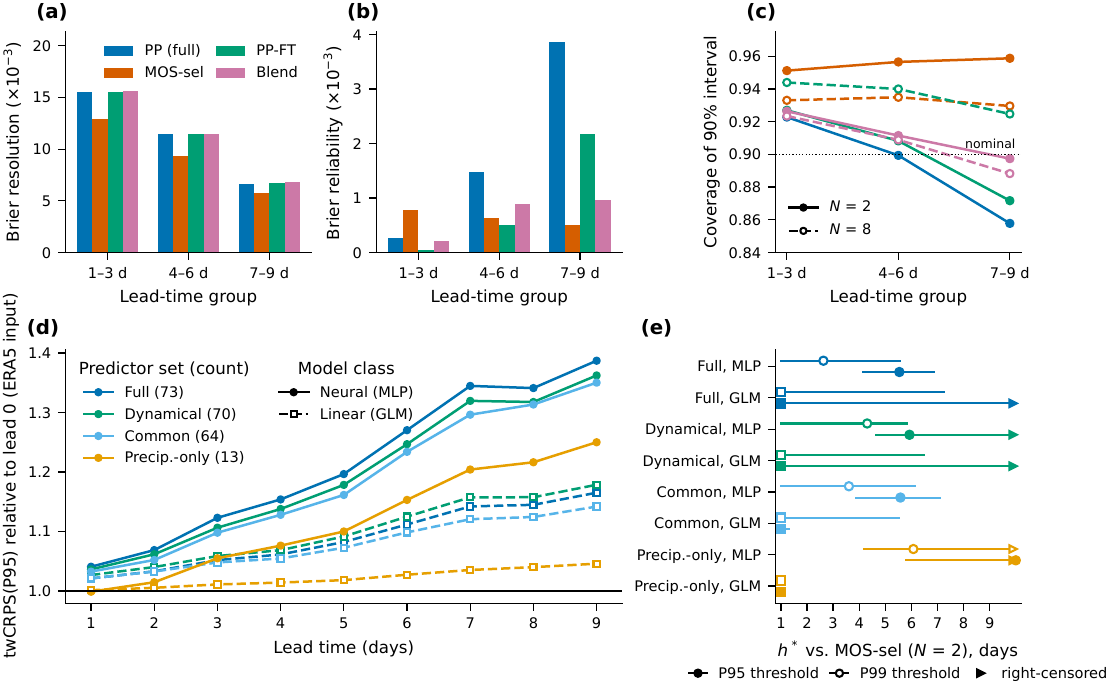}
\caption{Characterisation of the degradation (GraphCast\_small, P95). (a) Resolution and (b) reliability terms of the Brier score for the exceedance event, by lead-time group, $N = 2$. (c) Coverage of the central 90\% predictive interval for $N = 2$ (filled) and $N = 8$ (open). (d) twCRPS of eight PP variants relative to the same model applied to ERA5 (lead 0), as a function of lead time: four predictor sets and two model classes. (e) Validity horizon of the eight variants relative to MOS-sel with $N = 2$ at the P95 and P99 thresholds; arrows mark right-censoring.}
\label{fig:F4}
\end{figure*}

Second, relative to MOS trained on the same two seasons, the degradation was a loss of reliability, not of discrimination (Fig.~\ref{fig:F4}a--c; Table~\ref{tab:brier}).
At leads 7--9 the resolution term of PP remained above that of MOS-sel with two seasons, but its reliability term was about eight times larger: forecast probabilities of 0.7--1.0 corresponded to observed frequencies near 0.45, and the central 90\% interval covered 86\% of the observations.
MOS-sel with two seasons erred in the opposite direction, with intervals covering 95--96\% of the observations and a mean exceedance probability 25--31\% above the observed frequency; it was biased high rather than conservative.
With eight seasons the resolution of MOS-sel ($6.9 \times 10^{-3}$) exceeded that of PP.
The Brier skill score favoured MOS-sel at leads 7--9 for both archive sizes (0.104 and 0.131 against 0.054), although PP discriminated better than the two-season MOS.

\begin{table*}[pos=tbp]\centering
\footnotesize
\caption{Reliability, resolution and interval coverage of PP, MOS-sel and the two hybrid methods, by lead-time group and MOS archive size $N$.}\label{tab:brier}
\begin{tabular}{lrrrrrrrrrrrrr}\toprule
Method & $N$ & \multicolumn{3}{c}{Resolution ($\times10^{-3}$)} & \multicolumn{3}{c}{Reliability ($\times10^{-3}$)} & \multicolumn{3}{c}{BSS} & \multicolumn{3}{c}{Coverage of 90\% interval} \\
\cmidrule(lr){3-5}\cmidrule(lr){6-8}\cmidrule(lr){9-11}\cmidrule(lr){12-14}
 & & 1--3 d & 4--6 d & 7--9 d & 1--3 d & 4--6 d & 7--9 d & 1--3 d & 4--6 d & 7--9 d & 1--3 d & 4--6 d & 7--9 d \\ \midrule
PP & -- & 15.5 & 11.4 & 6.6 & 0.27 & 1.47 & 3.86 & 0.298 & 0.194 & 0.054 & \textbf{0.923} & \textbf{0.899} & 0.858 \\
MOS-sel & 2 & 13.0 & 9.4 & 5.7 & 0.78 & 0.64 & \textbf{0.51} & 0.239 & 0.173 & 0.104 & 0.951 & 0.956 & 0.959 \\
PP-FT & 2 & 15.6 & 11.5 & 6.7 & \textbf{0.05} & \textbf{0.50} & 2.18 & \textbf{0.302} & \textbf{0.214} & 0.088 & 0.927 & 0.908 & 0.872 \\
Blend & 2 & \textbf{15.7} & \textbf{11.5} & \textbf{6.8} & 0.21 & 0.89 & 0.97 & 0.301 & 0.207 & \textbf{0.114} & 0.926 & 0.911 & \textbf{0.897} \\
\midrule
PP & -- & 15.5 & 11.4 & 6.6 & 0.27 & 1.47 & 3.86 & 0.298 & 0.194 & 0.054 & \textbf{0.923} & \textbf{0.899} & 0.858 \\
MOS-sel & 8 & 15.5 & 11.6 & 6.9 & 0.21 & 0.15 & \textbf{0.23} & 0.299 & 0.222 & 0.131 & 0.933 & 0.935 & 0.930 \\
PP-FT & 8 & \textbf{16.1} & \textbf{12.0} & \textbf{7.0} & 0.32 & \textbf{0.12} & 0.32 & 0.307 & \textbf{0.230} & \textbf{0.131} & 0.944 & 0.940 & 0.925 \\
Blend & 8 & 16.0 & 11.8 & 7.0 & \textbf{0.07} & 0.34 & 0.50 & \textbf{0.309} & 0.223 & 0.127 & 0.923 & 0.909 & \textbf{0.888} \\
\bottomrule\end{tabular}
\par\vspace{2pt}{\footnotesize Brier-score decomposition for the event ``daily rainfall above the station P95'' (uncertainty term 51.9$\times10^{-3}$, climatological frequency 0.055); BSS relative to the sample frequency, computed from the Brier score itself; the reliability and resolution terms are computed on binned probabilities and therefore do not reproduce the BSS exactly. PP does not depend on $N$. Coverage: fraction of observations inside the central 90\% predictive interval (nominal 0.90). Test seasons 2018--2024, all 44 stations.}
\end{table*}

Third, the rate of degradation depended on the PP model itself (Fig.~\ref{fig:F4}d; Table~\ref{tab:B_g6}).
Relative to the score obtained with ERA5 input, the twCRPS of the full-predictor neural PP increased by 39\% by lead 9, that of the dynamical and common sets by 35--36\%, that of the precipitation-only set by 25\%, and that of the linear models by 5--18\%. Measured instead as the fraction of the lead-0 skill lost by lead 9, the full neural model lost 1.11, the precipitation-only neural model 0.92 and the linear models 0.84--0.91 (Table~\ref{tab:B_g6}); the precipitation-only model degraded most slowly on either measure.
On ERA5 the ordering was the reverse: the full neural model was best (2.08~mm against 2.21 for the precipitation-only model) and the linear models worst.
The two orderings crossed between leads 4 and 6: from lead 5 the precipitation-only neural PP outperformed the full neural PP with 90\% confidence at every lead (2.76 against 2.89~mm at lead 9), and the linear full-set PP outperformed its neural counterpart with 90\% confidence from lead 8 (from lead 6 at P99), its point estimate being lower from lead 6.
Removing the model precipitation from the predictor set did not slow the degradation; the precipitation-only set, which is also the smallest, did, and the design does not separate the effect of its size from that of its content.

The validity horizons of the eight variants follow the same ordering (Fig.~\ref{fig:F4}e).
Relative to MOS-sel with two seasons, the precipitation-only neural PP was not significantly outperformed at any lead within nine days, whereas the horizon was 5.9 days for the dynamical set and 5.5 days for the full set. Its point estimate ($h^* > 9$, bootstrap median 7.9 days, 49\% right-censored resamples) rests on a difference of 0.001~mm at lead 8; with the archives drawn for the hybrid comparison (Table~\ref{tab:B_lai}), MOS-sel was better by 0.01--0.05~mm at leads 7--9, and the crossing fell at 6.7 days. At P99 the full neural PP fell below climatology from lead 6, the precipitation-only model only from lead 7.

\subsection{Carrying reanalysis knowledge into forecast-based post-processing}
\label{sec:res-hybrid}

\begin{figure*}[pos=tbp]
\centering
\includegraphics[width=\linewidth]{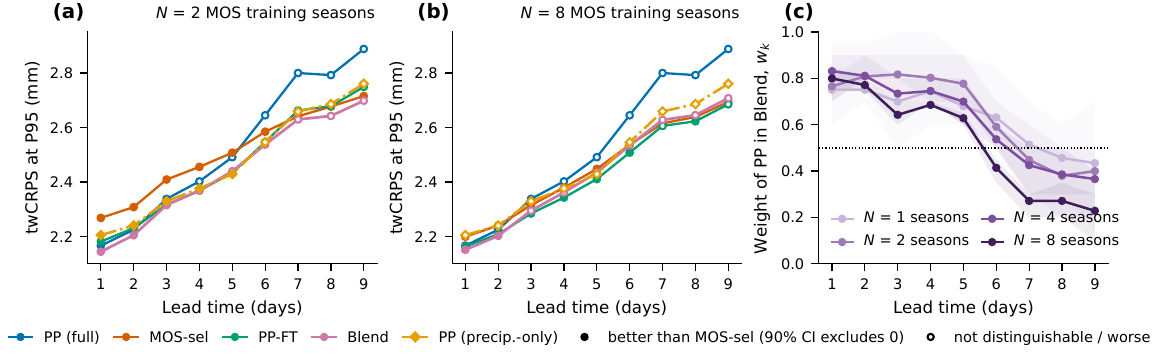}
\caption{Hybrid methods on GraphCast\_small (P95; five archives per season, drawn independently of the primary comparison). (a, b) twCRPS by lead time of PP, MOS-sel, PP-FT, Blend and the precipitation-only PP for archives of 2 and 8 seasons; filled markers denote a difference to MOS-sel whose 90\% interval excludes zero in favour of the method. (c) Weight of PP in the blend by lead time for archives of 1, 2, 4 and 8 seasons (mean over archives and test seasons; shading: interquartile range).}
\label{fig:F5}
\end{figure*}

Table~\ref{tab:lai} and Fig.~\ref{fig:F5} compare the four ways of using both data sources.

\emph{Blending.} Lead-dependent blending was better than PP for every archive size (by 1.6--3.5\% on the lead average, significant for $N \ge 2$) and better than MOS-sel for $N = 1$ and 2 (4.0\% and 2.6\%); for $N = 4$ and 8 its difference to MOS-sel was within the uncertainty ($-2.0$\% and $-0.5$\%).
At no lead and no archive size was Blend significantly worse than either component on any of the three forecast systems (Tables~\ref{tab:B_lai} and \ref{tab:B_e2}). Its regret relative to the better of PP and MOS-sel at each lead never exceeded 1.0\% on GraphCast\_small and HRES and 2.2\% on Pangu-Weather over all archive sizes and leads. For $N = 2$ the regret was negative on GraphCast\_small and HRES, that is, the blend was better than the pointwise best component.
At $N = 2$ the blend was significantly better than PP at every lead; at leads 7--9 it closed the whole PP--MOS gap (2.66~mm against 2.68 for MOS-sel and 2.83 for PP), and at leads 1--3 it improved on PP (2.22 against 2.24~mm).

Its mechanism is visible in Table~\ref{tab:brier}: at leads 7--9 the blend kept the resolution of PP ($6.8 \times 10^{-3}$) and reduced the reliability term to a quarter of that of PP ($0.97 \times 10^{-3}$).
The blending weight of PP decreased with lead time, from 0.8 at leads 1--3 to 0.4 at leads 7--9 for $N = 2$, and crossed 0.5 between leads 6 and 7 (Fig.~\ref{fig:F5}c). With eight seasons the PP weight remained 0.6--0.8 at leads 1--5 and still crossed 0.5 near lead 6, although $h^*$ was then 2.4 days; the crossing is therefore not an estimate of the horizon.

\begin{table*}[pos=tbp]\centering
\footnotesize
\caption{Four ways of carrying reanalysis knowledge into the post-processing of forecasts, compared with PP, MOS-sel and each other as a function of the MOS archive size $N$.}\label{tab:lai}
\begin{tabular}{lllll}\toprule
Comparison & $N$ = 1 & $N$ = 2 & $N$ = 4 & $N$ = 8 \\ \midrule
PP $-$ MOS-sel & $-2.5$ [$-8.8$; $+1.7$] & $+0.8$ [$-2.0$; $+3.5$] & $+1.2$ [$-1.9$; $+3.9$] & \textbf{$+3.1$} [$+1.2$; $+4.9$] \\
PP-FT $-$ PP & \textbf{$-2.4$} [$-3.8$; $-1.1$] & \textbf{$-2.6$} [$-4.5$; $-1.0$] & \textbf{$-3.4$} [$-5.1$; $-1.5$] & \textbf{$-4.0$} [$-5.8$; $-2.4$] \\
PP-FT $-$ MOS-sel & \textbf{$-4.8$} [$-10.5$; $-1.1$] & $-1.8$ [$-3.7$; $+0.1$] & \textbf{$-2.2$} [$-4.5$; $-0.7$] & \textbf{$-1.1$} [$-1.7$; $-0.5$] \\
Blend $-$ PP & $-1.6$ [$-3.6$; $+0.7$] & \textbf{$-3.4$} [$-4.8$; $-2.1$] & \textbf{$-3.2$} [$-4.5$; $-2.0$] & \textbf{$-3.5$} [$-4.6$; $-2.4$] \\
Blend $-$ MOS-sel & \textbf{$-4.0$} [$-8.6$; $-1.0$] & \textbf{$-2.6$} [$-4.6$; $-0.8$] & $-2.0$ [$-4.4$; $+0.3$] & $-0.5$ [$-1.4$; $+0.4$] \\
PP-FT $-$ Blend$^{\dagger}$ & $-0.8$ (0/0 of 9 leads) & $+0.8$ (0/0 of 9 leads) & $-0.2$ (0/0 of 9 leads) & $-0.6$ (4/0 of 9 leads) \\
\midrule
PP (precip.-only) $-$ MOS-sel & \textbf{$-4.7$} [$-10.7$; $-1.0$] & $-1.5$ [$-3.5$; $+0.3$] & $-1.1$ [$-3.7$; $+0.9$] & $+0.8$ [$-0.4$; $+1.9$] \\
PP (precip.-only) $-$ PP-FT & $+0.1$ [$-1.0$; $+1.2$] & $+0.3$ [$-1.1$; $+2.0$] & $+1.2$ [$-0.4$; $+2.6$] & \textbf{$+1.8$} [$+0.7$; $+3.0$] \\
PP (precip.-only) $-$ Blend & $-0.7$ [$-2.8$; $+1.0$] & \textbf{$+1.1$} [$+0.2$; $+2.1$] & \textbf{$+1.0$} [$+0.0$; $+1.9$] & \textbf{$+1.2$} [$+0.4$; $+2.1$] \\
\midrule
Stacking $-$ MOS-sel & -- & $-0.7$ [$-2.0$; $+0.0$] & -- & \textbf{$-0.9$} [$-1.5$; $-0.3$] \\
Stacking $-$ PP-FT & -- & $+1.1$ [$-0.9$; $+3.4$] & -- & $+0.2$ [$-0.3$; $+0.6$] \\
Stacking $-$ Blend & -- & \textbf{$+2.0$} [$+0.0$; $+4.6$] & -- & $-0.4$ [$-1.1$; $+0.3$] \\
\bottomrule\end{tabular}
\par\vspace{2pt}{\footnotesize Relative difference in twCRPS at the station P95 threshold, averaged over lead times 1--9 (negative: the first-named method is better), with 90\% season-block bootstrap intervals; bold: interval excludes zero, decided on the unrounded bounds (a bound shown as $\pm0.0$ lies within 0.05 of zero; the upper bound of Stacking $-$ MOS-sel at $N$ = 2 is zero to the stored precision, stacking coinciding with MOS-sel in 24 of 35 archives, Table~\ref{tab:B_g1}). $^{\dagger}$ Lead-averaged point estimate; in parentheses the number of leads at which PP-FT is significantly better / worse than Blend (lead-wise intervals, Table~\ref{tab:B_lai}). Stacking was evaluated for $N$ = 2 and 8 only. GraphCast\_small, test seasons 2018--2024.}
\end{table*}

\emph{Fine-tuning.} PP-FT improved on PP for every archive size (2.4--4.0\%) and on MOS-sel for $N = 1$, 4 and 8, but its gains were concentrated where PP had failed: at $N = 2$ PP-FT matched PP at leads 1--4 and improved on it at leads 5--9 (Table~\ref{tab:B_lai}).
PP-FT and Blend were not significantly different at any lead for $N \le 4$ (lead-averaged differences between $-0.8$\% and $+0.8$\%); at $N = 8$ PP-FT was significantly better than Blend at leads 6--9 and 0.6\% better on the lead average (Tables~\ref{tab:lai} and \ref{tab:B_lai}).
The safeguard that keeps the PP weights when no epoch improves the validation score was active in 37\% of the networks at $N = 1$ and 31\% at $N = 2$, and in 3\% at $N = 8$, where the mean validation gain of fine-tuning rose from 2.8\% to 4.3\%.

\emph{Precipitation-only PP.} The precipitation-only PP, which uses no forecast archive, was not significantly different from PP-FT for $N \le 4$ and 1.8\% worse at $N = 8$; it was significantly worse than Blend for $N = 2$ and 4 (1.0--1.1\%) and at $N = 8$ (1.2\%), and it was never significantly worse than MOS-sel on the lead average, including at $N = 8$ ($+0.8$\% [$-0.4$; $+1.9$]).
At the P99 threshold it was not significantly different from any hybrid method at any archive size.

\emph{Stacking.} Adding the PP quantiles to the MOS predictor set did not help with two seasons: the nested selection chose CSGD, which ignores the added predictors, in 24 of 35 archives, so that stacking coincided with MOS-sel in those cases, and where a network was selected the stacked model was significantly worse than PP at leads 1--2 (Table~\ref{tab:B_g1}).
With eight seasons stacking was 0.9\% better than MOS-sel and not significantly different from PP-FT and Blend.

\subsection{Replication on Pangu-Weather and IFS HRES}
\label{sec:res-e2}

\begin{figure*}[pos=tbp]
\centering
\includegraphics[width=\linewidth]{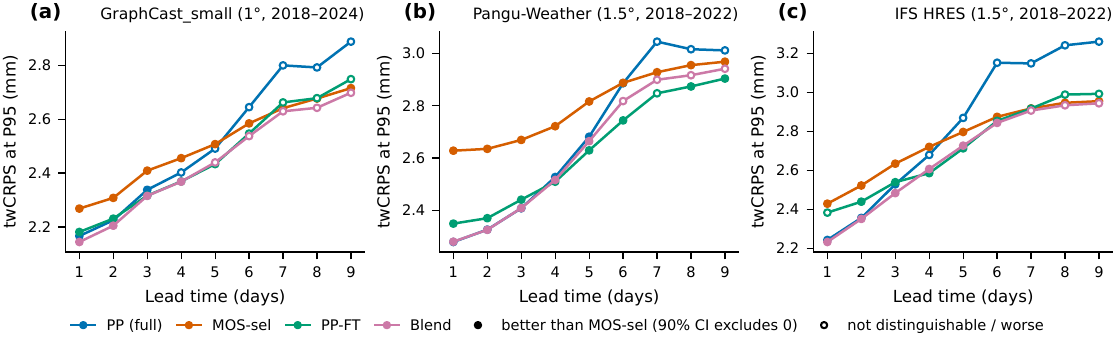}
\caption{twCRPS (P95) by lead time of PP, MOS-sel, PP-FT and Blend with two-season archives on (a) GraphCast\_small (1°, 2018--2024), (b) Pangu-Weather (1.5°, 2018--2022) and (c) IFS HRES (1.5°, 2018--2022). Filled markers denote a difference to MOS-sel whose 90\% interval excludes zero in favour of the method.}
\label{fig:F6}
\end{figure*}

The replication hypothesis, that at $N = 2$ a hybrid method improves on both PP and MOS-sel on the lead average, was confirmed on both systems (Fig.~\ref{fig:F6}; Table~\ref{tab:B_e2}).
On Pangu-Weather with $N = 2$, PP-FT and Blend improved on the lead-averaged twCRPS of both PP and MOS-sel (Holm-adjusted $p = 0.014$ for both); on HRES likewise ($p = 0.035$ and $0.001$).
The two systems were evaluated on the same stations and the same test days (2018--2022) as GraphCast\_small, so that the replication tests the transfer of the hybrid design to other forecast systems, not its behaviour on independent weather.
The horizon of PP was 6.0 days [5.2; $>$9] on Pangu-Weather and 4.4 days [3.2; 5.2] on HRES for $N = 2$; the shorter horizon on HRES is consistent with HRES providing its own skilful precipitation, which CSGD exploits from the first season, whereas Pangu-Weather provides none and its MOS with one season did not outperform PP at any lead.
On both systems PP-FT was significantly worse than PP at lead 1 (by 3\% on Pangu-Weather and 6\% on HRES at $N = 2$; Table~\ref{tab:B_e2}), whereas Blend was not worse than PP at any lead.
Initialising Pangu-Weather from HRES analyses instead of ERA5 changed the PP score by less than 1\% on average over leads when the same seasons are compared, with differences of either sign at single leads (Appendix~\ref{sec:app-robust}).

\subsection{Reforecasts of the model training period}
\label{sec:res-e5}

MOS-sel trained on seasons drawn from 2011--2015, inside the training period of GraphCast\_small, scored on the test seasons within a few per cent of MOS-sel trained on seasons outside that period: the relative differences were $+1.9$\% [$-2.9$; $+11.8$], $-0.4$\% [$-3.1$; $+2.2$] and $+1.6$\% [$+0.1$; $+3.5$] for $N = 2$, 4 and 5, none significant after Holm adjustment (Table~\ref{tab:C_e5}).
No degradation was detected, but the intervals do not exclude a degradation of a few per cent.

\subsection{Space, stations and the October--November 2020 floods}
\label{sec:res-space}

\begin{figure*}[pos=tbp]
\centering
\includegraphics[width=\linewidth]{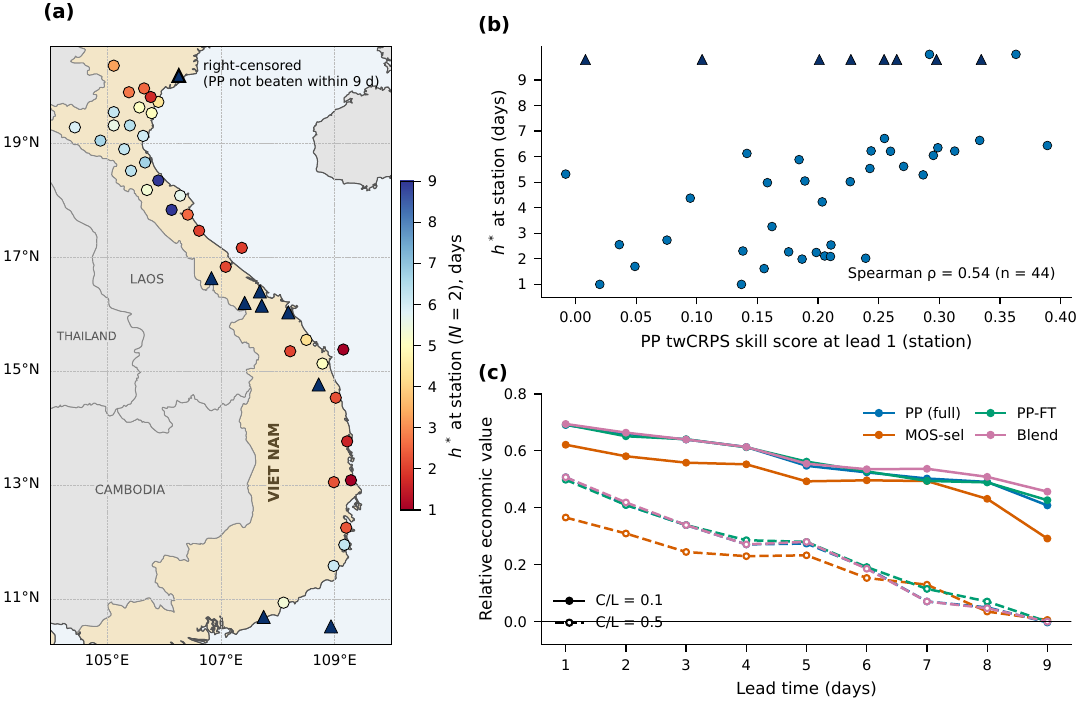}
\caption{(a) Validity horizon of PP relative to MOS-sel with two-season archives at each station; triangles mark stations at which PP was not outperformed within nine days. (b) Station horizon against the twCRPS skill score of PP at lead 1; censored stations are plotted at the top. (c) Relative economic value during 1 October -- 20 November 2020 for users with cost--loss ratios of 0.1 (filled) and 0.5 (open), as a function of lead time, for PP, MOS-sel ($N = 2$), PP-FT and Blend; the value is maximised over the probability threshold and uses the exceedance frequency of the period as reference.}
\label{fig:F7}
\end{figure*}

The horizon was longer in the north-central sub-region (5.9 days [4.3; $>$9] at $N = 2$) than in the south-central one (4.5 days [1.0; 5.8]), and with eight seasons the horizon in the south was left-censored at lead 1 (1.0 day [1.0; 3.5]; Table~\ref{tab:C_e8}, which also gives the strata by synoptic mechanism, whose intervals are too wide to rank them).
Station by station, $h^*$ ranged from 1 to beyond 9 days (Fig.~\ref{fig:F7}a): ten stations were right-censored, among them the mountain and foothill stations A~Luoi, Nam~Dong, Khe~Sanh and Ba~To and the windward lowland stations Hue, Ha~Tinh and Tuyen~Hoa, but also the coastal stations Da~Nang and La~Gi and the island of Phu~Quy, whereas other coastal and island stations such as Con~Co, Ly~Son, Tuy~Hoa and Nha~Trang had horizons of 1--2.5 days.
The station horizon correlated with the skill of PP on ERA5 at that station, which involves no forecast (Spearman $\rho = 0.39$), and more strongly with the skill of PP at lead 1 and with elevation (Table~\ref{tab:C_tram}; Fig.~\ref{fig:F7}b). The 44 stations are not spatially independent and the correlations are descriptive.

During the floods of October--November 2020, when 15\% of the station-days exceeded the station P95 against a climatological 5.5\%, PP discriminated exceedance days better than MOS-sel with two seasons at every lead (AUC 0.93 against 0.90 at lead 3, 0.81 against 0.78 at lead 9) and as well as MOS-sel with eight seasons up to lead 8 (Table~\ref{tab:D_value}).
In terms of relative economic value, the methods were close up to lead 7 (at a cost--loss ratio of 0.1: PP 0.50, MOS-sel 0.49, Blend 0.54) and separated at leads 8--9. At lead 9 and a cost--loss ratio of 0.1, Blend retained a value of 0.46, PP 0.41 and two-season MOS-sel 0.29; at a ratio of 0.2 the values were 0.45, 0.42 and 0.34. For a ratio of 0.5 the value of every method was at most 0.13 from lead 7 and vanished at lead 9 (Fig.~\ref{fig:F7}c; Table~\ref{tab:D_value}).
This is a single event, the probability thresholds were optimised in sample, and the result is descriptive.

\section{Discussion}
\label{sec:discussion}

\subsection{What the horizon measures and why it lies where it does}
\label{sec:disc-mech}

The validity horizon is the lead time at which the error of the forecast predictors outweighs the information advantage of a model fitted to 21 seasons rather than to two.
That PP becomes overconfident when the forecast is worse than the analysis, and that a model fitted to forecasts shrinks toward climatology as skill decays, are expected from the structure of the two approaches \citep{marzban2006reanalysis,wilks2019statistical}; what the results add is where, for an AI model and a given archive size, the crossing lies, and how it depends on the model.
Three observations constrain the interpretation.
Since the random error of the predictors accounted for less than a third of the gap at leads 7--9, the larger part is a change, with lead time, of the conditional relationship between predictors and rainfall, which MOS learns directly and PP cannot; since PP kept its resolution relative to two-season MOS, the change manifests itself as overconfidence.
Two mechanisms can produce such a change and the present design does not separate them.
One is the accumulation of systematic forecast error in the fields that organise heavy rainfall; the other is the loss of variance with lead time that deterministic models trained with a squared loss exhibit, which flattens the conditional relationship and calls for shrinkage toward climatology rather than for the variance-restoring quantile mapping of PP-adapt, a correction known to inflate noise \citep{maraun2013inflation}.
The failure of PP-adapt is consistent with both.
That the loss was fastest for the full-predictor neural model and slowest for the precipitation-only model is consistent with a model of many degrees of freedom extrapolating the fine structure learned from reanalysis into regions of predictor space that forecasts populate but analyses do not. The precipitation-only set, however, is also the smallest and differs in content, and the result is best read in the light of what that set is.
The ERA5 precipitation is the short-range forecast of the reanalysis model, and GraphCast\_small is trained to reproduce it; a PP on that predictor is a MOS trained on 21 seasons of one model's precipitation and transferred to a model whose precipitation imitates it.
The same principle governs the MOS side, where a four-parameter model is preferable to a network until five seasons are available.

The physical geography of the region sharpens the picture, provided that it is read in terms of what the predictors resolve.
Seven of the ten stations at which PP was never outperformed within nine days (A~Luoi, Nam~Dong, Khe~Sanh, Ba~To, Hue, Ha~Tinh, Tuyen~Hoa) lie on the windward side of the Truong~Son range, in the mountains or at their foot.
Heavy autumn rainfall in the region arises when the north-easterly monsoon flow and cold surges in the lowest levels converge with easterly flow in the lower and middle troposphere from the western North Pacific, which often carries tropical depression-type disturbances, and when the range blocks this flow, producing convergence over the coastal plain and forced ascent on the windward slopes \citep{yokoi2008collaborative,chen2012interannual,wang2023extreme}.
At grid lengths of 1° and 1.5°, comparable to the combined width of the coastal plain and the range, these terrain-induced circulations are not resolved: the upslope wind follows the synoptic-scale low-level flow against the range rather than the local orographic ascent (Section~\ref{sec:predictors}), and the zonal component of the vapour transport, integrated to 300~hPa, carries the deep easterly moisture flux. The mid-tropospheric easterlies enter only through this integral, since no wind at those levels was used as a separate predictor.
What PP learns from reanalysis is therefore the station-specific response to a synoptic configuration of onshore low-level flow, deep easterly moisture transport and embedded disturbances, the local enhancement entering through the station embedding and the terrain descriptors; this response is stationary over 21 seasons, and the synoptic configuration remains predictable at medium range, which is consistent with the long horizons at these stations.
The same configuration concentrates the rainfall along the coast when the convergence occurs ahead of the barrier, as at Da~Nang in December 2018 \citep{wang2023extreme}, which is consistent with Da~Nang being right-censored as well.
Most of the stations where MOS overtook PP within one or two days are coastal or island stations, whose rainfall depends more on the position of individual disturbances, for which the forecast error at a given lead matters more than the long record; the pattern is not exclusive, since La~Gi and the island of Phu~Quy were also right-censored, and the station horizons carry wide intervals.
Where PP is skilful on ERA5, which involves no forecast, it also tends to remain valid longer ($\rho = 0.39$, Section~\ref{sec:res-space}).
The 2020 season contributed disproportionately to the advantage of PP: an archive of two seasons has not seen an event of that magnitude, whereas 21 seasons of reanalysis contain several.

\subsection{Relation to previous work}
\label{sec:disc-lit}

The qualitative ranking of PP and MOS by lead time, and the use of reanalysis to obtain a post-processor with the advantages of both, were established for physics-based models \citep{marzban2006reanalysis,wilson2002umos}; the present study quantifies the ranking for an AI model as a function of the archive size and compares four ways of combining the two sources on three systems.

The finding of \citet{li2026diffusion} that fine-tuning their reanalysis-trained diffusion generator on forecast states raised its error at every lead, the penalty growing with lead, differs from the outcome here for two reasons.
The generator is a highly flexible model, the class for which the principle above predicts the largest harm from fitting to forecast errors, and no safeguard against degradation is described for its fine-tuning. Here fine-tuning was harmful where PP was already good (lead 1 on Pangu-Weather and HRES) and helpful where PP had failed. The safeguard that keeps the PP weights when the archive does not support an improvement was active in a third of the networks with one or two seasons.
Lead-dependent blending avoids the harm because its weights are chosen per lead on the archive, and it reduces, when the archive is large, to the practice of weighting the forecast-based model more at longer leads.
Averaging quantiles rather than probabilities, as the blend does, yields sharper combined forecasts \citep{lichtendahl2013quantiles}, whereas a linear pool of calibrated probability forecasts is underdispersed and requires recalibration \citep{ranjan2010combining}; the lead-wise weights chosen on the archive act as that recalibration. The time-adaptive training schemes for short archives of \citet{lang2020remember} address a related problem for physics-based models.
The usefulness of reanalysis pretraining followed by adaptation on forecasts has been shown for the forecast model itself \citep{rasp2021resnet}; the present results transfer the idea to post-processing and show that, for the amount of forecast data typically available, the simplest form of transfer is the safest.

For an open AI model, the archive can in principle be extended by reforecasts, as for physics-based systems \citep{hamill2006reforecasts,hamill2008probabilistic}, including reforecasts of the model training period, for which no degradation as MOS training data was detected (Section~\ref{sec:res-e5}), although one of a few per cent was not excluded; the scenario in which the present results apply most directly is therefore that of a closed or recently changed model.

\subsection{Operational implications}
\label{sec:disc-ops}

Table~\ref{tab:T7} summarises the guidance that follows from Table~\ref{tab:lai} as a function of the archive size, for the conditions of the study.
Reanalysis knowledge remains useful at short leads even when forecast data are no longer scarce: with eight seasons the blending weights of PP were still 0.6--0.8 at leads 1--5.
For flood warning, where the cost of a miss exceeds that of a false alarm, the warning value of PP and of the blend exceeded that of two-season MOS at leads 8--9 in the 2020 case; up to lead 7 the methods were close, and for users with balanced costs the value of every method was small from lead 7 and vanished at lead 9.
At the most extreme threshold, P99, no hybrid method was significantly better than the precipitation-only PP for any archive size: with two to eight seasons of forecasts, nothing detectable was added to the information in 21 seasons of reanalysis about the rarest events.

\begin{table*}[pos=tbp]\centering
\small
\caption{Post-processing of AI-model precipitation forecasts at stations as a function of the number $N$ of available forecast seasons, as supported by Table~\ref{tab:lai} (GraphCast\_small initialised from ERA5 at 1°, central Viet Nam, P95 threshold, twCRPS averaged over leads 1--9). A method is listed as better or worse than MOS-sel when the 90\% interval of the difference excludes zero; $A > B$: $A$ significantly better than $B$; $A \approx B$: interval of the difference includes zero.}\label{tab:T7}
\begin{tabular}{@{}c>{\raggedright\arraybackslash}p{0.17\linewidth}>{\raggedright\arraybackslash}p{0.21\linewidth}>{\raggedright\arraybackslash}p{0.11\linewidth}>{\raggedright\arraybackslash}p{0.395\linewidth}@{}}\toprule
$N$ & Better than MOS-sel & Not distinguishable from MOS-sel & Worse than MOS-sel & Comparisons between the hybrid methods \\ \midrule
1 & PP-FT, Blend, PP (precip.-only) & PP (worse at lead 9) & -- & PP-FT $\approx$ PP (precip.-only); Blend $\approx$ PP (precip.-only); PP-FT $\approx$ Blend at every lead \\ \addlinespace
2 & Blend & PP, PP-FT, PP (precip.-only), stacking & -- & Blend $>$ PP (precip.-only), stacking; Blend $\approx$ PP-FT at every lead; PP-FT $\approx$ PP (precip.-only) \\ \addlinespace
4 & PP-FT & PP, Blend, PP (precip.-only) & -- & Blend $>$ PP (precip.-only); Blend $\approx$ PP-FT at every lead; PP-FT $\approx$ PP (precip.-only) \\ \addlinespace
8 & PP-FT, stacking & Blend, PP (precip.-only) & PP ($+3.1$\%) & PP-FT, Blend $>$ PP (precip.-only); PP-FT $>$ Blend at leads 6--9 (by 0.6\% on the lead average); stacking $\approx$ PP-FT, Blend \\
\bottomrule\end{tabular}
\end{table*}

\subsection{Limitations}
\label{sec:limitations}

The study concerns one region, one season of the year and 44 stations that are not spatially independent; the test period comprises seven seasons, one of which, 2020, contained floods without precedent in the record, and the bootstrap intervals are conditional on these seasons, the jackknife giving a standard error of 0.9 days for the two-season horizon.
Skill at leads 7--9 is low for every method, and at lead 9 the full-predictor PP is worse than climatology at P95, so that the differences there, although significant, are differences between forecasts of limited value.
All systems are deterministic, and GraphCast\_small at 1° and 13 levels was used because forecasts had to be produced for every day of fourteen seasons.
The full model at 0.25° and 37 levels represents the flow over the Truong~Son range in more detail, and its systematic errors in the fields that organise orographic rainfall, and with them the horizon, may differ; since more accurate forecast fields benefit PP and MOS alike, the direction of the change is not determined by the present results, and the horizons obtained on Pangu-Weather and HRES at 1.5° (6.0 and 4.4 days for $N = 2$) indicate the range to be expected across forecast systems.
The forecasts were initialised from ERA5, which is not available in real time: its preliminary release, ERA5T, follows with a delay of about five days, and an operational AI model is initialised from IFS or GFS analyses, so that a PP trained on ERA5 receives predictors whose distribution differs from that of its training data from the initial time onward.
MOS and the blend, trained on forecasts with the same initialisation, would absorb this shift, whereas PP would not, so that the horizons reported here may be optimistic for real-time operation.
The only test of the shift, Pangu-Weather initialised from HRES analyses for three seasons, changed the twCRPS of PP by less than 1\% on the lead average and slightly improved it at lead 1 (Appendix~\ref{sec:app-robust}). It does not extend to GraphCast\_small, which requires the accumulated precipitation as an input that operational analyses do not provide; the version of GraphCast fine-tuned on HRES analyses and released with the model \citep{lam2023graphcast} is the natural system for an operationally initialised replication.
The MOS archives were drawn from seasons on both sides of the test season, which corresponds to a reforecast setting rather than to the strictly causal setting of real-time operation.
Three comparisons that could qualify the conclusions were not made: a MOS with the precipitation-only predictor set, a MOS trained on reforecasts covering the 21 seasons of the reanalysis record, and a blend of PP with climatology. The last would separate the information in the forecast archive from the shrinkage that any blending with a less sharp distribution provides. The predictor-set analysis, likewise, does not separate the size of the precipitation-only set from its content.
The P99 results, the regional and station-level horizons and the 2020 case are descriptive.
The hybrid methods and the predictor-set analysis were formulated after the confirmatory results were known, and the stacking and predictor-set analyses were run on GraphCast\_small only.
Statements of equivalence in this paper mean that a 90\% interval includes zero, not that a non-inferiority margin was met; the regret bounds in Section~\ref{sec:res-hybrid} give the magnitudes that the data allow.
All models under-forecast the most extreme totals, as the coverage of the 95th predictive percentile on exceedance days in 2020 (0.72--0.91; Table~\ref{tab:D_e12}) shows.

\section{Conclusions}
\label{sec:conclusion}

The trade-off between reanalysis-trained and forecast-trained post-processing, known qualitatively for physics-based models, has here been quantified for an AI weather model.
For heavy daily rainfall at 44 stations in central Viet Nam, the reanalysis-trained model remained competitive with two-season MOS to about five and a half days and was not significantly outperformed at leads 1--5 even with eight seasons of forecasts.
The horizon is governed by how MOS learns as its archive grows, falling in a step rather than along a slope when a neural MOS replaces a parametric one, and by how the PP model responds to forecast error, a small precipitation-only model degrading far more slowly than a large one.

Two implications follow for practice.
First, the reanalysis record is not a stop-gap to be discarded once forecasts accumulate: with eight seasons the blended forecasts still drew 60--80\% of their weight from PP at short leads, and at the rarest events nothing learned from the forecast archive detectably improved on the reanalysis-trained model.
Second, how the two sources are combined matters more than whether they are: lead-dependent blending of quantiles was never significantly worse than either component on three forecast systems, whereas fine-tuning the reanalysis-trained network on a short archive could harm the shortest lead, and stacking added nothing with two seasons.

The main caveats are a single region and season, seven test seasons dominated by the floods of 2020, deterministic forecasts from a 1° configuration of the AI model initialised from reanalysis, predictors that represent the synoptic-scale flow rather than the terrain-induced circulations, and the absence of three comparisons that would sharpen the interpretation, in particular a blend of PP with climatology.
Extending the design to other regions, to the full-resolution and operationally initialised versions of the AI models and to predictors of the mid-tropospheric easterly flow, and testing those comparisons, are the natural next steps.

\section*{Declaration of competing interest}
The authors declare that they have no known competing financial interests or personal relationships that could have appeared to influence the work reported in this paper.

\section*{Data and code availability}
ERA5 is available from the Copernicus Climate Data Store; the GraphCast\_small parameters from Google DeepMind; the Pangu-Weather and IFS HRES forecasts from WeatherBench~2 \citep{rasp2024weatherbench2}; IBTrACS from NOAA; SRTM from CGIAR-CSI.
The station observations were provided by the Viet Nam Meteorological and Hydrological Administration and are subject to its terms of use.
The analysis code, the pre-specified analysis plans and the GraphCast\_small forecasts cut to the study domain will be made publicly available upon publication.

\section*{Declaration of generative AI and AI-assisted technologies in the manuscript preparation process}
During the preparation of this work the authors used Claude (Anthropic) to draft and revise the text, to write analysis, table-generation and figure code, and to cross-check the reported numbers against the result files.
After using this tool, the authors reviewed and edited the content as needed and take full responsibility for the content of the publication.

\section*{Funding}
This research did not receive any specific grant from funding agencies in the public, commercial, or not-for-profit sectors.

\section*{Acknowledgements}
The authors thank the Viet Nam Meteorological and Hydrological Administration for the station observations, the Copernicus Climate Change Service for ERA5, Google DeepMind for the GraphCast model parameters, and the WeatherBench~2 team for the forecast archive.

\printcredits

\bibliographystyle{cas-model2-names}
\bibliography{refs}

\appendix
\clearpage\onecolumn
\newcommand{\apptabsize}{\scriptsize}
\newcommand{\appnotesize}{\scriptsize}
\newcommand{\apptabskip}{0.9em}
\setlength{\tabcolsep}{3.5pt}
\captionsetup{skip=2pt}
\newcommand{\haibang}[4]{\par\noindent
  \begin{minipage}[t]{#1\linewidth}\vspace{0pt}\input{bang/#2}\end{minipage}\hfill
  \begin{minipage}[t]{#3\linewidth}\vspace{0pt}#4\end{minipage}\par}

\section{Stations}
\label{sec:app-stations}
\setcounter{table}{0}
\renewcommand{\thetable}{\thesection.\arabic{table}}
\par\noindent\begin{minipage}{\linewidth}\centering
\apptabsize
\captionof{table}{The 47 candidate stations of central Viet Nam and their use in this study.}\label{tab:A_tram}
\adjustbox{max width=\linewidth}{%
\begin{tabular}{llrrrrrrrlcllrrrrrrrl}\toprule
Station & Reg. & Lat. & Lon. & Elev. & P95 & P99 & Valid & Rem. & Used & \quad & Station & Reg. & Lat. & Lon. & Elev. & P95 & P99 & Valid & Rem. & Used \\ \midrule
Hoi Xuan & BTB & 20.37 & 105.12 & 68 & 28.4 & 67.9 & 100\% & 0 & yes & & Dong Ha & BTB & 16.83 & 107.08 & 2 & 60.1 & 146.0 & 100\% & 0 & yes \\
Yen Dinh & BTB & 19.97 & 105.65 & 10 & 26.4 & 81.6 & 100\% & 0 & yes & & Khe Sanh & BTB & 16.63 & 106.83 & 264 & 42.5 & 123.7 & 100\% & 0 & yes \\
Sam Son & BTB & 19.73 & 105.90 & 9 & 30.8 & 110.9 & 70\% & 0 & yes & & Hue & BTB & 16.40 & 107.68 & 19 & 80.6 & 178.5 & 100\% & 4 & yes \\
Bai Thuong & BTB & 19.90 & 105.38 & 26 & 29.5 & 83.8 & 100\% & 0 & yes & & A Luoi & BTB & 16.20 & 107.42 & 255 & 73.8 & 229.3 & 100\% & 0 & yes \\
Thanh Hoa & BTB & 19.82 & 105.77 & 4 & 31.5 & 96.3 & 100\% & 0 & yes & & Nam Dong & BTB & 16.15 & 107.72 & 248 & 85.3 & 258.9 & 100\% & 1 & yes \\
Nhu Xuan & BTB & 19.63 & 105.57 & 7 & 32.0 & 88.8 & 100\% & 0 & yes & & Da Nang & NTB & 16.03 & 108.18 & 10 & 60.9 & 161.0 & 100\% & 0 & yes \\
Tinh Gia & BTB & 19.53 & 105.78 & 11 & 37.2 & 107.9 & 100\% & 0 & yes & & Tam Ky & NTB & 15.55 & 108.50 & 10 & 73.5 & 185.2 & 100\% & 0 & yes \\
Quy Chau & BTB & 19.55 & 105.12 & 173 & 25.6 & 76.2 & 100\% & 0 & yes & & Tra My & NTB & 15.35 & 108.22 & 193 & 91.5 & 227.3 & 100\% & 0 & yes \\
Tuong Duong & BTB & 19.28 & 104.43 & 132 & 21.5 & 64.7 & 100\% & 0 & yes & & Quang Ngai & NTB & 15.13 & 108.78 & 5 & 67.9 & 160.2 & 100\% & 0 & yes \\
Quy Hop & BTB & 19.32 & 105.12 & 133 & 26.0 & 78.9 & 100\% & 0 & yes & & Ly Son & NTB & 15.38 & 109.15 & 0 & 55.7 & 156.4 & 100\% & 0 & yes \\
Tay Hieu & BTB & 19.32 & 105.40 & 89 & 28.3 & 101.8 & 100\% & 0 & yes & & Ba To & NTB & 14.77 & 108.72 & 196 & 90.8 & 199.8 & 100\% & 0 & yes \\
Con Cuong & BTB & 19.05 & 104.88 & 36 & 30.0 & 91.5 & 100\% & 0 & yes & & Hoai Nhon & NTB & 14.53 & 109.02 & 18 & 55.1 & 131.1 & 100\% & 0 & yes \\
Quynh Luu & BTB & 19.13 & 105.63 & 4 & 35.9 & 114.9 & 100\% & 0 & yes & & An Nhon & NTB & 13.87 & 109.10 & 6 & 40.1 & 101.9 & 60\% & 0 & no \\
Do Luong & BTB & 18.90 & 105.30 & 18 & 34.9 & 96.8 & 100\% & 1 & yes & & Quy Nhon & NTB & 13.77 & 109.22 & 13 & 49.0 & 121.7 & 100\% & 0 & yes \\
Vinh & BTB & 18.67 & 105.67 & 12 & 41.2 & 129.3 & 100\% & 1 & yes & & Son Hoa & NTB & 13.05 & 108.98 & 39 & 39.4 & 99.1 & 100\% & 0 & yes \\
Huong Son & BTB & 18.52 & 105.42 & 13 & 37.8 & 107.2 & 100\% & 0 & yes & & Tuy Hoa & NTB & 13.08 & 109.28 & 5 & 53.4 & 123.2 & 100\% & 1 & yes \\
Ha Tinh & BTB & 18.35 & 105.90 & 8 & 54.6 & 158.9 & 100\% & 0 & yes & & Nha Trang & NTB & 12.25 & 109.20 & 0 & 39.2 & 100.7 & 100\% & 1 & yes \\
Huong Khe & BTB & 18.18 & 105.70 & 23 & 47.0 & 156.0 & 100\% & 0 & yes & & Cam Ranh & NTB & 11.95 & 109.17 & 41 & 33.8 & 90.3 & 100\% & 0 & yes \\
Hoanh Son & BTB & 17.93 & 106.47 & 183 & 38.7 & 131.4 & 37\% & 0 & no & & Phan Rang & NTB & 11.58 & 108.98 & 6 & 20.5 & 59.4 & 100\% & 0 & yes \\
Ky Anh & BTB & 18.08 & 106.28 & 8 & 60.1 & 163.4 & 87\% & 0 & yes & & Phan Thiet & NTB & 10.93 & 108.10 & 7 & 20.5 & 50.5 & 100\% & 0 & yes \\
Tuyen Hoa & BTB & 17.83 & 106.13 & 18 & 46.6 & 170.2 & 100\% & 0 & yes & & La Gi & NTB & 10.68 & 107.75 & 34 & 26.1 & 54.5 & 100\% & 0 & yes \\
Dong Hoi & BTB & 17.47 & 106.62 & 2 & 48.0 & 155.9 & 100\% & 0 & yes & & Phu Quy & NTB & 10.52 & 108.93 & 6 & 26.3 & 68.9 & 100\% & 0 & yes \\
Ba Don & BTB & 17.75 & 106.42 & 5 & 44.0 & 131.9 & 100\% & 0 & yes & & Phan Ri & NTB & 11.17 & 108.57 & 0 & 5.7 & 32.8 & 43\% & 0 & no \\
Con Co & BTB & 17.17 & 107.37 & 0 & 48.8 & 116.4 & 97\% & 0 & yes & &  &  &  &  &  &  &  &  &  &  \\
\bottomrule\end{tabular}}
\par\vspace{2pt}{\appnotesize Reg.: BTB north-central, NTB south-central. Lat., Lon. in °N, °E; Elev. in m. P95, P99: daily-rainfall percentiles over all days (dry days included) of the August--January seasons 1995--2015 (mm; P90 in the released station file). Valid: share of station-days with a valid observation in 1995--2024. Rem.: isolated extreme values discarded by the quality control. Three stations with fewer than 10 complete climatological seasons were not used. Coordinates of five stations were taken from the town location where the station file gave none; La Gi uses the coordinates of the Ham Tan station. Diacritics are omitted.}
\end{minipage}\par\vspace{\apptabskip}

\section{Scores by lead time}
\label{sec:app-leads}
\setcounter{table}{0}
\renewcommand{\thetable}{\thesection.\arabic{table}}
Tables~\ref{tab:B_e1} to \ref{tab:B_g1} give the numbers behind Figs.~\ref{fig:F3} to \ref{fig:F6}.
\par\noindent\begin{minipage}{\linewidth}\centering
\apptabsize
\captionof{table}{twCRPS (P95) of every method by lead time, GraphCast\_small, test seasons 2018--2024.}\label{tab:B_e1}
\adjustbox{max width=\linewidth}{%
\begin{tabular}{lrrrrrrrrrr}\toprule
Method & $N$ & 1 & 2 & 3 & 4 & 5 & 6 & 7 & 8 & 9 \\ \midrule
PP (neural) & -- & \textbf{2.167} & 2.225 & 2.338 & 2.402 & 2.491 & 2.645 & 2.800 & 2.792 & 2.888 \\
PP (linear) & -- & 2.407 & 2.436 & 2.480 & 2.502 & 2.552 & 2.621 & 2.693 & 2.699 & 2.747 \\
PP-$\sigma$ & 2 & 2.167 & \textbf{2.223} & 2.330 & 2.391 & 2.484 & 2.627 & 2.765 & 2.775 & 2.863 \\
PP-adapt & 2 & 2.225 & 2.301 & 2.419 & 2.457 & 2.527 & 2.692 & 2.881 & 2.895 & 2.991 \\
MOS-sel & 1 & 2.395 & 2.430 & 2.502 & 2.528 & 2.577 & 2.637 & 2.687 & 2.717 & 2.753 \\
MOS-sel & 2 & 2.354 & 2.383 & 2.454 & 2.494 & 2.537 & 2.605 & 2.653 & 2.687 & 2.721 \\
MOS-sel & 8 & 2.197 & 2.238 & \textbf{2.313} & \textbf{2.377} & \textbf{2.445} & \textbf{2.534} & \textbf{2.615} & \textbf{2.636} & \textbf{2.692} \\
MOS (MLP) & 2 & 2.423 & 2.448 & 2.491 & 2.521 & 2.562 & 2.633 & 2.702 & 2.707 & 2.760 \\
CSGD & 2 & 2.361 & 2.389 & 2.461 & 2.502 & 2.543 & 2.604 & 2.651 & 2.688 & 2.720 \\
Quantile mapping & 2 & 4.546 & 4.615 & 4.901 & 5.082 & 5.467 & 5.824 & 6.062 & 6.555 & 6.485 \\
Raw model precipitation & -- & 2.785 & 2.804 & 2.896 & 2.927 & 2.981 & 3.098 & 3.207 & 3.143 & 3.187 \\
Climatology & -- & 2.805 & 2.805 & 2.805 & 2.805 & 2.805 & 2.805 & 2.805 & 2.805 & 2.805 \\
\bottomrule\end{tabular}}
\par\vspace{2pt}{\appnotesize Bold: lowest value at each lead. twCRPS at the station P95 threshold (mm), averaged over the 44 stations and the seven test seasons; MOS values are averaged over the five training archives per season. PP-$\sigma$ and PP-adapt are the predictor-uncertainty and distribution-adaptation variants of PP. Quantile mapping: the forecast precipitation is mapped from its distribution in the two-season archive (per lead and station) to the station climatology 1995--2015 (Section 3.5); it and the raw model precipitation are deterministic.}
\end{minipage}\par\vspace{\apptabskip}

\par\noindent\begin{minipage}{\linewidth}\centering
\apptabsize
\captionof{table}{Score difference $\Delta_k$ between PP and MOS-sel by lead time $k$ and archive size $N$.}\label{tab:B_e4}
\adjustbox{max width=\linewidth}{%
\begin{tabular}{rrrrrrrrrr}\toprule
$N$ & 1 & 2 & 3 & 4 & 5 & 6 & 7 & 8 & 9 \\ \midrule
1 & $-0.298^{\ast}$ & $-0.264^{\ast}$ & $-0.203^{\ast}$ & $-0.163^{\ast}$ & $-0.118$ & $-0.015$ & $+0.094$ & $+0.065$ & $+0.126^{\ast}$ \\
2 & $-0.146^{\ast}$ & $-0.123^{\ast}$ & $-0.096^{\ast}$ & $-0.075$ & $-0.036$ & $+0.045$ & $+0.145^{\ast}$ & $+0.104^{\ast}$ & $+0.162^{\ast}$ \\
3 & $-0.129^{\ast}$ & $-0.107^{\ast}$ & $-0.082^{\ast}$ & $-0.063$ & $-0.028$ & $+0.051$ & $+0.145^{\ast}$ & $+0.108^{\ast}$ & $+0.164^{\ast}$ \\
4 & $-0.124^{\ast}$ & $-0.104^{\ast}$ & $-0.066$ & $-0.051$ & $-0.021$ & $+0.057$ & $+0.148^{\ast}$ & $+0.114^{\ast}$ & $+0.163^{\ast}$ \\
5 & $-0.086^{\ast}$ & $-0.066^{\ast}$ & $-0.029$ & $-0.019$ & $+0.005$ & $+0.075$ & $+0.157^{\ast}$ & $+0.131^{\ast}$ & $+0.176^{\ast}$ \\
6 & $-0.056^{\ast}$ & $-0.036$ & $+0.005$ & $+0.011$ & $+0.032$ & $+0.099^{\ast}$ & $+0.171^{\ast}$ & $+0.144^{\ast}$ & $+0.187^{\ast}$ \\
7 & $-0.037$ & $-0.020$ & $+0.020$ & $+0.027$ & $+0.047$ & $+0.109^{\ast}$ & $+0.183^{\ast}$ & $+0.153^{\ast}$ & $+0.196^{\ast}$ \\
8 & $-0.031$ & $-0.015$ & $+0.023$ & $+0.025$ & $+0.045$ & $+0.109^{\ast}$ & $+0.186^{\ast}$ & $+0.155^{\ast}$ & $+0.196^{\ast}$ \\
\bottomrule\end{tabular}}
\par\vspace{2pt}{\appnotesize $\Delta_k$ = twCRPS(PP) $-$ twCRPS(MOS-sel) at P95 (mm); negative values favour PP. $^{\ast}$: 90\% season-block bootstrap interval excludes zero. Up to ten $N$-season archives per test season.}
\end{minipage}\par\vspace{\apptabskip}

\par\noindent\begin{minipage}{\linewidth}\centering
\apptabsize
\captionof{table}{twCRPS (P95) of the hybrid methods by lead time and archive size, GraphCast\_small, test seasons 2018--2024.}\label{tab:B_lai}
\adjustbox{max width=\linewidth}{%
\begin{tabular}{rlrrrrrrrrr}\toprule
$N$ & Method & 1 & 2 & 3 & 4 & 5 & 6 & 7 & 8 & 9 \\ \midrule
1 & PP & \textbf{2.167} & \textbf{2.225} & 2.338 & 2.402 & 2.491 & 2.645 & 2.800 & 2.792 & 2.888 \\
1 & MOS-sel & 2.419 & 2.452 & 2.517 & 2.544 & 2.593 & 2.643 & 2.692 & 2.715 & 2.754 \\
1 & PP-FT & 2.186 & 2.237 & \textbf{2.325} & \textbf{2.373} & 2.436 & 2.552 & 2.667 & \textbf{2.681} & \textbf{2.749} \\
1 & Blend & 2.177 & 2.229 & 2.359 & 2.401 & 2.476 & 2.583 & 2.699 & 2.692 & 2.775 \\
1 & PP (precip.-only) & 2.205 & 2.240 & 2.329 & 2.376 & \textbf{2.429} & \textbf{2.546} & \textbf{2.659} & 2.686 & 2.760 \\
\midrule
2 & PP & 2.167 & 2.225 & 2.338 & 2.402 & 2.491 & 2.645 & 2.800 & 2.792 & 2.888 \\
2 & MOS-sel & 2.268 & 2.308 & 2.409 & 2.455 & 2.508 & 2.584 & 2.641 & 2.677 & 2.715 \\
2 & PP-FT & 2.181 & 2.231 & 2.317 & 2.369 & 2.433 & 2.547 & 2.662 & 2.678 & 2.749 \\
2 & Blend & \textbf{2.144} & \textbf{2.205} & \textbf{2.316} & \textbf{2.368} & 2.440 & \textbf{2.537} & \textbf{2.629} & \textbf{2.642} & \textbf{2.698} \\
2 & PP (precip.-only) & 2.205 & 2.240 & 2.329 & 2.376 & \textbf{2.429} & 2.546 & 2.659 & 2.686 & 2.760 \\
\midrule
4 & PP & 2.167 & 2.225 & 2.338 & 2.402 & 2.491 & 2.645 & 2.800 & 2.792 & 2.888 \\
4 & MOS-sel & 2.269 & 2.308 & 2.380 & 2.432 & 2.491 & 2.570 & 2.641 & 2.672 & 2.714 \\
4 & PP-FT & 2.167 & 2.218 & \textbf{2.302} & \textbf{2.354} & \textbf{2.422} & \textbf{2.523} & \textbf{2.633} & \textbf{2.648} & 2.709 \\
4 & Blend & \textbf{2.155} & \textbf{2.209} & 2.311 & 2.367 & 2.439 & 2.539 & 2.639 & 2.653 & \textbf{2.706} \\
4 & PP (precip.-only) & 2.205 & 2.240 & 2.329 & 2.376 & 2.429 & 2.546 & 2.659 & 2.686 & 2.760 \\
\midrule
8 & PP & 2.167 & 2.225 & 2.338 & 2.402 & 2.491 & 2.645 & 2.800 & 2.792 & 2.888 \\
8 & MOS-sel & 2.199 & 2.240 & 2.315 & 2.379 & 2.448 & 2.536 & 2.615 & 2.639 & 2.694 \\
8 & PP-FT & 2.164 & 2.209 & \textbf{2.285} & \textbf{2.343} & \textbf{2.411} & \textbf{2.508} & \textbf{2.606} & \textbf{2.623} & \textbf{2.685} \\
8 & Blend & \textbf{2.151} & \textbf{2.203} & 2.295 & 2.362 & 2.435 & 2.534 & 2.628 & 2.645 & 2.708 \\
8 & PP (precip.-only) & 2.205 & 2.240 & 2.329 & 2.376 & 2.429 & 2.546 & 2.659 & 2.686 & 2.760 \\
\bottomrule\end{tabular}}
\par\vspace{2pt}{\appnotesize Bold: lowest value at each lead within the block. twCRPS at P95 (mm) averaged over stations, test seasons and the five training archives per season. PP and PP (precip.-only) do not depend on $N$ and are repeated for reference.}
\end{minipage}\par\vspace{\apptabskip}

\par\noindent\begin{minipage}{\linewidth}\centering
\apptabsize
\captionof{table}{Cross-system validation: twCRPS (P95) by lead time for Pangu-Weather and IFS HRES.}\label{tab:B_e2}
\adjustbox{max width=\linewidth}{%
\begin{tabular}{llrrrrrrrrrr}\toprule
System & $N$ & Method & 1 & 2 & 3 & 4 & 5 & 6 & 7 & 8 & 9 \\ \midrule
Pangu-Weather & 1 & PP & \textbf{2.280} & \textbf{2.327} & \textbf{2.408} & 2.528 & 2.681 & 2.886 & 3.044 & 3.015 & 3.011 \\
Pangu-Weather & 1 & MOS-sel & 2.808 & 2.809 & 2.834 & 2.863 & 2.921 & 2.970 & 2.992 & 3.019 & 3.018 \\
Pangu-Weather & 1 & PP-FT & 2.358 & 2.382 & 2.454 & \textbf{2.525} & \textbf{2.642} & \textbf{2.766} & \textbf{2.872} & \textbf{2.888} & \textbf{2.920} \\
Pangu-Weather & 1 & Blend & 2.308 & 2.373 & 2.462 & 2.562 & 2.708 & 2.880 & 2.945 & 2.968 & 2.979 \\
Pangu-Weather & 2 & PP & \textbf{2.280} & 2.327 & \textbf{2.408} & 2.528 & 2.681 & 2.886 & 3.044 & 3.015 & 3.011 \\
Pangu-Weather & 2 & MOS-sel & 2.628 & 2.635 & 2.669 & 2.722 & 2.816 & 2.887 & 2.928 & 2.955 & 2.968 \\
Pangu-Weather & 2 & PP-FT & 2.350 & 2.370 & 2.441 & \textbf{2.510} & \textbf{2.629} & \textbf{2.744} & \textbf{2.847} & \textbf{2.873} & \textbf{2.903} \\
Pangu-Weather & 2 & Blend & 2.281 & \textbf{2.326} & 2.409 & 2.516 & 2.664 & 2.818 & 2.899 & 2.916 & 2.941 \\
Pangu-Weather & 4 & PP & \textbf{2.280} & 2.327 & 2.408 & 2.528 & 2.681 & 2.886 & 3.044 & 3.015 & 3.011 \\
Pangu-Weather & 4 & MOS-sel & 2.472 & 2.485 & 2.538 & 2.605 & 2.724 & 2.809 & 2.867 & 2.875 & 2.902 \\
Pangu-Weather & 4 & PP-FT & 2.366 & 2.386 & 2.452 & 2.513 & \textbf{2.621} & \textbf{2.720} & \textbf{2.804} & \textbf{2.838} & \textbf{2.870} \\
Pangu-Weather & 4 & Blend & 2.280 & \textbf{2.323} & \textbf{2.403} & \textbf{2.509} & 2.654 & 2.801 & 2.862 & 2.872 & 2.904 \\
\midrule
IFS HRES & 1 & PP & \textbf{2.242} & \textbf{2.355} & 2.528 & 2.679 & 2.869 & 3.152 & 3.148 & 3.241 & 3.260 \\
IFS HRES & 1 & MOS-sel & 2.577 & 2.653 & 2.733 & 2.802 & 2.859 & 2.925 & 2.961 & \textbf{2.986} & 2.995 \\
IFS HRES & 1 & PP-FT & 2.425 & 2.491 & 2.583 & 2.634 & \textbf{2.751} & \textbf{2.891} & \textbf{2.957} & 3.021 & 3.013 \\
IFS HRES & 1 & Blend & 2.265 & 2.371 & \textbf{2.513} & \textbf{2.625} & 2.766 & 2.920 & 2.958 & 2.999 & \textbf{2.990} \\
IFS HRES & 2 & PP & 2.242 & 2.355 & 2.528 & 2.679 & 2.869 & 3.152 & 3.148 & 3.241 & 3.260 \\
IFS HRES & 2 & MOS-sel & 2.428 & 2.522 & 2.634 & 2.720 & 2.796 & 2.874 & 2.917 & 2.946 & 2.955 \\
IFS HRES & 2 & PP-FT & 2.382 & 2.438 & 2.539 & \textbf{2.585} & \textbf{2.712} & 2.853 & 2.917 & 2.988 & 2.992 \\
IFS HRES & 2 & Blend & \textbf{2.232} & \textbf{2.350} & \textbf{2.483} & 2.606 & 2.726 & \textbf{2.843} & \textbf{2.906} & \textbf{2.933} & \textbf{2.944} \\
IFS HRES & 4 & PP & 2.242 & 2.355 & 2.528 & 2.679 & 2.869 & 3.152 & 3.148 & 3.241 & 3.260 \\
IFS HRES & 4 & MOS-sel & 2.406 & 2.510 & 2.633 & 2.720 & 2.794 & 2.871 & 2.905 & 2.940 & 2.954 \\
IFS HRES & 4 & PP-FT & 2.407 & 2.455 & 2.548 & \textbf{2.582} & \textbf{2.703} & \textbf{2.822} & \textbf{2.880} & 2.952 & 2.965 \\
IFS HRES & 4 & Blend & \textbf{2.234} & \textbf{2.341} & \textbf{2.487} & 2.618 & 2.732 & 2.850 & 2.894 & \textbf{2.927} & \textbf{2.945} \\
\midrule
Pangu (HRES init.) & 1 & PP & \textbf{2.785} & \textbf{2.870} & \textbf{2.949} & 3.083 & 3.290 & 3.519 & 3.669 & 3.601 & 3.812 \\
Pangu (HRES init.) & 1 & MOS-sel & 3.460 & 3.456 & 3.486 & 3.538 & 3.631 & 3.702 & 3.730 & 3.618 & 3.795 \\
Pangu (HRES init.) & 1 & PP-FT & 2.842 & 2.891 & 2.976 & \textbf{3.063} & \textbf{3.213} & \textbf{3.381} & \textbf{3.512} & \textbf{3.447} & \textbf{3.688} \\
Pangu (HRES init.) & 1 & Blend & 2.823 & 2.899 & 2.967 & 3.092 & 3.274 & 3.458 & 3.587 & 3.520 & 3.742 \\
Pangu (HRES init.) & 2 & PP & \textbf{2.785} & \textbf{2.870} & 2.949 & 3.083 & 3.290 & 3.519 & 3.669 & 3.601 & 3.812 \\
Pangu (HRES init.) & 2 & MOS-sel & 3.185 & 3.191 & 3.248 & 3.311 & 3.435 & 3.543 & 3.627 & 3.527 & 3.719 \\
Pangu (HRES init.) & 2 & PP-FT & 2.870 & 2.913 & 2.991 & 3.073 & \textbf{3.204} & \textbf{3.360} & \textbf{3.456} & \textbf{3.385} & \textbf{3.628} \\
Pangu (HRES init.) & 2 & Blend & 2.790 & 2.870 & \textbf{2.948} & \textbf{3.064} & 3.246 & 3.448 & 3.541 & 3.450 & 3.684 \\
\bottomrule\end{tabular}}
\par\vspace{2pt}{\appnotesize Bold: lowest value at each lead within the block. twCRPS at P95 (mm), 1.5° grids from WeatherBench 2, test seasons 2018--2022 (Pangu initialised from HRES analyses: 2020--2022). PP uses the common predictor set for Pangu (no model precipitation) and the full set for HRES.}
\end{minipage}\par\vspace{\apptabskip}

\par\noindent\begin{minipage}{\linewidth}\centering
\apptabsize
\captionof{table}{Predictor-set and model-class sensitivity: twCRPS (P95) of eight PP variants by lead time on GraphCast\_small forecasts, and their validity horizons.}\label{tab:B_g6}
\adjustbox{max width=\linewidth}{%
\begin{tabular}{llrrrrrrrrrrrll}\toprule
Predictor set & Model & 0 & 1 & 2 & 3 & 4 & 5 & 6 & 7 & 8 & 9 & Skill lost & $h^*$ (P95) & $h^*$ (P99) \\ \midrule
Full & neural & \textbf{2.082} & \textbf{2.167} & 2.225 & 2.338 & 2.402 & 2.491 & 2.645 & 2.800 & 2.792 & 2.888 & 1.11 & 5.5 [4.1; 6.9] & 2.6 [1.0; 5.6] \\
Full & linear & 2.358 & 2.407 & 2.436 & 2.480 & 2.502 & 2.552 & 2.621 & 2.693 & 2.699 & \textbf{2.747} & 0.87 & 1.0 [1.0; $>$9] & 1.0 [1.0; 7.2] \\
Dynamical & neural & 2.094 & 2.170 & \textbf{2.223} & \textbf{2.316} & 2.382 & 2.467 & 2.611 & 2.763 & 2.759 & 2.853 & 1.07 & 5.9 [4.6; $>$9] & 4.3 [1.0; 5.8] \\
Dynamical & linear & 2.345 & 2.407 & 2.439 & 2.482 & 2.506 & 2.559 & 2.638 & 2.714 & 2.714 & 2.763 & 0.91 & 1.0 [1.0; $>$9] & 1.0 [1.0; 6.5] \\
Common & neural & 2.141 & 2.211 & 2.252 & 2.351 & 2.415 & 2.487 & 2.642 & 2.776 & 2.812 & 2.891 & 1.13 & 5.6 [3.9; 7.1] & 3.6 [1.0; 6.1] \\
Common & linear & 2.412 & 2.463 & 2.491 & 2.528 & 2.544 & 2.587 & 2.650 & 2.703 & 2.712 & 2.755 & 0.87 & 1.0 [1.0; 1.3] & 1.0 [1.0; 5.5] \\
Precip.-only & neural & 2.208 & 2.205 & 2.240 & 2.329 & \textbf{2.376} & \textbf{2.429} & \textbf{2.546} & \textbf{2.659} & \textbf{2.686} & 2.760 & 0.92 & $>$9 [5.8; $>$9] & 6.1 [4.2; $>$9] \\
Precip.-only & linear & 2.661 & 2.664 & 2.674 & 2.689 & 2.698 & 2.709 & 2.733 & 2.754 & 2.767 & 2.782 & 0.84 & 1.0 [1.0; 1.0] & 1.0 [1.0; 1.0] \\
\bottomrule\end{tabular}}
\par\vspace{2pt}{\appnotesize Bold: lowest value at each lead. Skill lost: (twCRPS at lead 9 $-$ twCRPS at lead 0) / (twCRPS of climatology $-$ twCRPS at lead 0), i.e. the fraction of the lead-0 skill lost by lead 9 (climatology: 2.805 mm). The $h^*$ estimate and interval of the full neural model differ slightly from Table~\ref{tab:h} because the archives were re-drawn with a different seed in this analysis. Lead 0: the same model applied to ERA5 for the same station-days. $h^*$ relative to MOS-sel with $N$ = 2, with 90\% intervals; $>$9 denotes right-censoring. Full: 73 predictors; dynamical: 70; common (no 700-hPa vertical velocity): 64; precipitation-only: 13.}
\end{minipage}\par\vspace{\apptabskip}

\par\noindent\begin{minipage}{\linewidth}\centering
\apptabsize
\captionof{table}{Stacking by lead time, GraphCast\_small, $N$ = 2 and 8.}\label{tab:B_g1}
\adjustbox{max width=\linewidth}{%
\begin{tabular}{rlrrrrrrrrr}\toprule
$N$ & Compared with & 1 & 2 & 3 & 4 & 5 & 6 & 7 & 8 & 9 \\ \midrule
2 & Stacking (absolute) & 2.262 & 2.299 & 2.375 & 2.425 & 2.477 & 2.564 & 2.628 & 2.667 & 2.713 \\
2 & $-$ PP & $+0.096^{\ast}$ & $+0.074^{\ast}$ & $+0.037$ & $+0.023$ & $-0.014$ & $-0.081$ & $-0.172^{\ast}$ & $-0.125^{\ast}$ & $-0.175^{\ast}$ \\
2 & $-$ MOS-sel & $-0.006$ & $-0.009$ & $-0.034$ & $-0.030$ & $-0.030$ & $-0.021$ & $-0.013$ & $-0.010$ & $-0.003$ \\
2 & $-$ PP-FT & $+0.081^{\ast}$ & $+0.068^{\ast}$ & $+0.059$ & $+0.056^{\ast}$ & $+0.044$ & $+0.017$ & $-0.034$ & $-0.011$ & $-0.036$ \\
2 & $-$ Blend & $+0.118^{\ast}$ & $+0.094^{\ast}$ & $+0.059$ & $+0.057$ & $+0.037$ & $+0.026$ & $-0.002$ & $+0.025$ & $+0.014$ \\
\midrule
8 & Stacking (absolute) & 2.175 & 2.217 & 2.291 & 2.357 & 2.418 & 2.514 & 2.600 & 2.624 & 2.679 \\
8 & $-$ PP & $+0.009$ & $-0.008$ & $-0.047^{\ast}$ & $-0.045^{\ast}$ & $-0.073^{\ast}$ & $-0.130^{\ast}$ & $-0.200^{\ast}$ & $-0.168^{\ast}$ & $-0.208^{\ast}$ \\
8 & $-$ MOS-sel & $-0.024^{\ast}$ & $-0.024^{\ast}$ & $-0.024^{\ast}$ & $-0.022^{\ast}$ & $-0.030^{\ast}$ & $-0.022^{\ast}$ & $-0.015$ & $-0.014$ & $-0.014$ \\
8 & $-$ PP-FT & $+0.012$ & $+0.008$ & $+0.006$ & $+0.014$ & $+0.008$ & $+0.007$ & $-0.006$ & $+0.001$ & $-0.006$ \\
8 & $-$ Blend & $+0.024$ & $+0.014$ & $-0.004$ & $-0.005$ & $-0.016$ & $-0.020^{\ast}$ & $-0.027^{\ast}$ & $-0.021^{\ast}$ & $-0.028^{\ast}$ \\
\bottomrule\end{tabular}}
\par\vspace{2pt}{\appnotesize twCRPS at P95 (mm) of stacking (PP quantiles added to the MOS predictor set) and its paired differences to the other methods; $^{\ast}$: 90\% interval excludes zero. With $N$ = 2 the nested selection chose CSGD, which ignores the added predictors, in 24 of 35 archives, so stacking coincides with MOS-sel in those cases.}
\end{minipage}\par\vspace{\apptabskip}

\section{Robustness and auxiliary analyses}
\label{sec:app-robust}
\setcounter{table}{0}
\renewcommand{\thetable}{\thesection.\arabic{table}}
Initialising Pangu-Weather from HRES analyses instead of ERA5, compared on the same seasons (2020--2022), changed the twCRPS of PP by $-0.020$~mm [$-0.039$; $-0.000$] at lead 1 and by $-0.220$~mm [$-0.507$; $-0.001$] at lead 8 in favour of the HRES initialisation, and by $+0.02$ to $+0.04$~mm, not significant, at leads 2--5; averaged over leads the difference was below 1\% of the score. The HRES-initialised rows of Table~\ref{tab:B_e2} cover 2020--2022 only and are not directly comparable with the ERA5-initialised rows, which cover 2018--2022.
\par\noindent
  \begin{minipage}[t]{0.385\linewidth}\vspace{0pt}\par\noindent\begin{minipage}{\linewidth}\centering
\apptabsize
\captionof{table}{Sensitivity of $h^*$ to the omission of single test seasons.}\label{tab:C_jack}
\adjustbox{max width=\linewidth}{%
\begin{tabular}{lrrrrr}\toprule
Thr. & $N$ & $h^*$ & Jackknife range & Min.\ season & s.e. \\ \midrule
P90 & 1 & 6.19 & [5.97; 6.66] & 2021 & 0.55 \\
P90 & 2 & 5.83 & [5.31; 6.14] & 2020 & 0.69 \\
P90 & 8 & 2.21 & [1.14; 2.96] & 2020 & 1.44 \\
P95 & 1 & 5.92 & [5.51; 6.27] & 2020 & 0.55 \\
P95 & 2 & 5.54 & [4.78; 5.85] & 2020 & 0.88 \\
P95 & 8 & 2.34 & [1.34; 2.79] & 2020 & 1.15 \\
\bottomrule\end{tabular}}
\par\vspace{2pt}{\appnotesize Leave-one-season-out jackknife over the seven test seasons (MOS-sel, five archives per season). $h^*$: all seasons; min.\ season: the omitted season that gives the lowest $h^*$; s.e.: jackknife standard error.}
\end{minipage}\par\vspace{\apptabskip}
\end{minipage}\hfill
  \begin{minipage}[t]{0.585\linewidth}\vspace{0pt}\par\noindent\begin{minipage}{\linewidth}\centering
\apptabsize
\captionof{table}{Validity horizon of the PP variants that model predictor uncertainty or distribution shift (P95, MOS-sel).}\label{tab:C_bienthe}
\adjustbox{max width=\linewidth}{%
\begin{tabular}{llll}\toprule
Variant & $N$ = 1 & $N$ = 2 & $N$ = 8 \\ \midrule
PP & 5.9 [4.9; $>$9] & 5.5 [4.1; 7.2] & 2.3 [1.0; 5.0] \\
PP-$\sigma$ & 6.2 [5.2; $>$9] & 5.7 [4.3; $>$9] & 2.5 [1.0; 5.1] \\
PP-adapt & 5.1 [1.7; 6.1] & 5.1 [1.7; 6.1] & 1.8 [1.0; 3.3] \\
PP-$\sigma$a & 5.3 [2.2; 6.4] & 5.4 [1.9; 6.4] & 2.2 [1.0; 4.7] \\
$\Delta h^*$ & $-0.65$ [$-3.90$; $+0.00$] & $-0.25$ [$-3.12$; $+0.41$] & $-0.12$ [$-1.56$; $+0.87$] \\
\bottomrule\end{tabular}}
\par\vspace{2pt}{\appnotesize PP-$\sigma$: mixture over 20 analogue residual draws added to the dynamical predictors; PP-adapt: per-lead, per-station quantile mapping of each dynamical predictor from the forecast to the ERA5 distribution; PP-$\sigma$a: both. $\Delta h^*$ = $h^*$(PP-$\sigma$a) $-$ $h^*$(PP), bootstrap median and 90\% interval; the pre-specified hypothesis that the adaptation extends $h^*$ was rejected.}
\end{minipage}\par\vspace{\apptabskip}
\end{minipage}\par
\par\noindent\begin{minipage}{\linewidth}\centering
\apptabsize
\captionof{table}{Decomposition of the PP--MOS gap at $N$ = 2 (P95, mm).}\label{tab:C_e3}
\adjustbox{max width=\linewidth}{%
\begin{tabular}{rlllll}\toprule
$k$ & $\Delta_k$ & $G_{\mathrm{unc}}$ & $G_{\mathrm{dist}}$ & $G_{\mathrm{res}}$ & $G_{\mathrm{unc}}/\Delta_k$ \\ \midrule
1 & $-0.187$ [$-0.334$; $-0.065$] & $+0.001$ [$-0.003$; $+0.005$] & $-0.057$ [$-0.111$; $-0.012$] & $-0.131$ [$-0.260$; $-0.028$] & -- \\
2 & $-0.158$ [$-0.295$; $-0.045$] & $+0.006$ [$-0.001$; $+0.014$] & $-0.073$ [$-0.150$; $-0.016$] & $-0.090$ [$-0.210$; $+0.008$] & -- \\
3 & $-0.116$ [$-0.233$; $-0.023$] & $+0.012$ [$+0.003$; $+0.021$] & $-0.077$ [$-0.151$; $-0.021$] & $-0.051$ [$-0.155$; $+0.027$] & -- \\
4 & $-0.092$ [$-0.195$; $-0.007$] & $+0.018$ [$+0.006$; $+0.031$] & $-0.049$ [$-0.108$; $-0.002$] & $-0.061$ [$-0.154$; $+0.012$] & -- \\
5 & $-0.046$ [$-0.158$; $+0.053$] & $+0.015$ [$+0.003$; $+0.029$] & $-0.028$ [$-0.080$; $+0.017$] & $-0.033$ [$-0.135$; $+0.050$] & -- \\
6 & $+0.040$ [$-0.062$; $+0.136$] & $+0.025$ [$+0.010$; $+0.041$] & $-0.039$ [$-0.103$; $+0.025$] & $+0.054$ [$-0.039$; $+0.152$] & -- \\
7 & $+0.146$ [$+0.018$; $+0.274$] & $+0.044$ [$+0.020$; $+0.071$] & $-0.072$ [$-0.172$; $+0.034$] & $+0.174$ [$+0.044$; $+0.327$] & 0.30 [0.14; 0.90] \\
8 & $+0.105$ [$+0.007$; $+0.209$] & $+0.033$ [$+0.010$; $+0.058$] & $-0.088$ [$-0.162$; $-0.007$] & $+0.160$ [$+0.050$; $+0.284$] & 0.31 [0.04; 1.05] \\
9 & $+0.167$ [$+0.066$; $+0.276$] & $+0.038$ [$+0.012$; $+0.064$] & $-0.091$ [$-0.156$; $-0.038$] & $+0.220$ [$+0.118$; $+0.338$] & 0.23 [0.09; 0.51] \\
\bottomrule\end{tabular}}
\par\vspace{2pt}{\appnotesize $G_{\mathrm{unc}}$ = twCRPS(PP) $-$ twCRPS(PP-$\sigma$); $G_{\mathrm{dist}}$ = twCRPS(PP-$\sigma$) $-$ twCRPS(PP-$\sigma$a); $G_{\mathrm{res}}$ = twCRPS(PP-$\sigma$a) $-$ twCRPS(MOS-sel). The share $G_{\mathrm{unc}}/\Delta_k$ is reported only where the lower bound of $\Delta_k$ exceeds zero (leads 7, 8, 9). The pre-specified hypothesis that predictor uncertainty accounts for at least half of the gap was not decided under its decision rule.}
\end{minipage}\par\vspace{\apptabskip}

\par\noindent
  \begin{minipage}[t]{0.6\linewidth}\vspace{0pt}\par\noindent\begin{minipage}{\linewidth}\centering
\apptabsize
\captionof{table}{Diebold--Mariano test of the lead-wise PP--MOS-sel difference (P95).}\label{tab:C_dm}
\adjustbox{max width=\linewidth}{%
\begin{tabular}{rrrrrrrrrr}\toprule
$N$ & 1 & 2 & 3 & 4 & 5 & 6 & 7 & 8 & 9 \\ \midrule
1 & $-4.87^{\ast}$ & $-4.55^{\ast}$ & $-3.39^{\ast}$ & $-2.51^{\ast}$ & $-1.58$ & $+0.13$ & $+1.54$ & $+1.31$ & $+2.07$ \\
2 & $-4.27^{\ast}$ & $-3.92^{\ast}$ & $-2.53^{\ast}$ & $-1.86$ & $-0.84$ & $+0.67$ & $+1.93$ & $+1.74$ & $+2.37$ \\
8 & $-1.23$ & $-0.51$ & $+0.85$ & $+0.86$ & $+1.43$ & $+2.86^{\ast}$ & $+3.46^{\ast}$ & $+3.51^{\ast}$ & $+3.71^{\ast}$ \\
\bottomrule\end{tabular}}
\par\vspace{2pt}{\appnotesize Diebold--Mariano statistic on the daily mean score difference (PP $-$ MOS-sel) over the 1250 test days (2 August to 31 January of 2018--2023 and 2 August to 31 December 2024), HAC variance with lag 7; negative values favour PP; $^{\ast}$: Holm-adjusted $p < 0.10$ within each $N$.}
\end{minipage}\par\vspace{\apptabskip}
\end{minipage}\hfill
  \begin{minipage}[t]{0.37\linewidth}\vspace{0pt}\par\noindent\begin{minipage}{\linewidth}\centering
\apptabsize
\captionof{table}{Reforecasts of the model training period as MOS training data.}\label{tab:C_e5}
\adjustbox{max width=\linewidth}{%
\begin{tabular}{lrrrr}\toprule
$N$ & Difference & 90\% interval & $p$ & Holm $p$ \\ \midrule
2 & $+1.9$\% & [$-2.9$\%; $+11.8$\%] & 0.66 & 1.00 \\
4 & $-0.4$\% & [$-3.1$\%; $+2.2$\%] & 0.79 & 1.00 \\
5 & $+1.6$\% & [$+0.1$\%; $+3.5$\%] & 0.07 & 0.20 \\
\bottomrule\end{tabular}}
\par\vspace{2pt}{\appnotesize Relative difference in twCRPS (P95), averaged over leads 1--9 on the test seasons 2018--2024, between MOS-sel trained on $N$ seasons drawn from 2011--2015 (inside the training period of GraphCast\_small) and MOS-sel trained on $N$ seasons outside that period; $p$: two-sided bootstrap.}
\end{minipage}\par\vspace{\apptabskip}
\end{minipage}\par
\par\noindent
  \begin{minipage}[t]{0.52\linewidth}\vspace{0pt}\par\noindent\begin{minipage}{\linewidth}\centering
\apptabsize
\captionof{table}{Validity horizon by sub-region and synoptic mechanism (P95, MOS-sel).}\label{tab:C_e8}
\adjustbox{max width=\linewidth}{%
\begin{tabular}{lrrll}\toprule
Stratum & Station-days & Exceedances & $h^*$, $N$ = 2 & $h^*$, $N$ = 8 \\ \midrule
\multicolumn{5}{l}{\emph{Sub-region}} \\
\quad North-central & 34,998 & 1,949 & 5.9 [4.3; $>$9] & 2.7 [1.0; 5.7] \\
\quad South-central & 20,000 & 1,064 & 4.5 [1.0; 5.8] & 1.0 [1.0; 3.5] \\
\addlinespace
\multicolumn{5}{l}{\emph{Mechanism, cyclone radius 500 km}} \\
\quad Tropical cyclone & 2,986 & 787 & 5.0 [1.3; $>$9] & 2.3 [1.3; 5.3] \\
\quad Cold surge & 8,557 & 203 & 6.4 [3.1; $>$9] & 3.4 [1.0; 7.1] \\
\quad Both & 66 & 2 & 1.0 [1.0; $>$9] & 1.0 [1.0; $>$9] \\
\quad Neither & 43,389 & 2,021 & 5.8 [4.8; 7.0] & 3.3 [1.0; 5.3] \\
\addlinespace
\multicolumn{5}{l}{\emph{Mechanism, cyclone radius 300 km}} \\
\quad Tropical cyclone & 1,295 & 498 & $>$9 [1.0; $>$9] & -- \\
\quad Cold surge & 8,592 & 203 & 6.3 [3.1; 7.7] & -- \\
\quad Both & 31 & 2 & 1.0 [1.0; 1.0] & -- \\
\quad Neither & 45,080 & 2,310 & 5.3 [3.8; 6.6] & -- \\
\addlinespace
\multicolumn{5}{l}{\emph{Mechanism, cyclone radius 700 km}} \\
\quad Tropical cyclone & 4,657 & 874 & 4.9 [2.0; $>$9] & -- \\
\quad Cold surge & 8,441 & 201 & 6.3 [3.1; $>$9] & -- \\
\quad Both & 182 & 4 & 1.0 [1.0; $>$9] & -- \\
\quad Neither & 41,718 & 1,934 & 6.1 [5.1; $>$9] & -- \\
\bottomrule\end{tabular}}
\par\vspace{2pt}{\appnotesize Tropical-cyclone days: a cyclone centre within the given radius of the station on the same day, from IBTrACS \citep{knapp2010ibtracs}; cold-surge days: ERA5 925-hPa meridional wind below $-$8 m s$^{-1}$ averaged over 15°N, 110--117.5°E, following \citet{chang2005synoptic}. Exceedances: station-days above the station P95. The 300- and 700-km radii were evaluated for $N$ = 2 only.}
\end{minipage}\par\vspace{\apptabskip}
\end{minipage}\hfill
  \begin{minipage}[t]{0.455\linewidth}\vspace{0pt}\par\noindent\begin{minipage}{\linewidth}\centering
\apptabsize
\captionof{table}{Model family selected by MOS-sel as a function of the archive size.}\label{tab:C_chonmos}
\adjustbox{max width=\linewidth}{%
\begin{tabular}{rrrrrl}\toprule
$N$ & Archives & CSGD & GLM & MLP & Validation twCRPS \\ \midrule
1 & 56 & 30 & 13 & 13 & 2.928 / 3.171 / 3.102 \\
2 & 70 & 61 & 1 & 8 & 2.587 / 2.775 / 2.721 \\
3 & 70 & 48 & 0 & 22 & 2.695 / 2.828 / 2.738 \\
4 & 70 & 26 & 0 & 44 & 2.615 / 2.700 / 2.590 \\
5 & 70 & 4 & 0 & 66 & 2.632 / 2.707 / 2.586 \\
6 & 70 & 2 & 0 & 68 & 2.676 / 2.749 / 2.610 \\
7 & 56 & 0 & 0 & 56 & 2.639 / 2.704 / 2.567 \\
8 & 7 & 0 & 0 & 7 & 2.712 / 2.785 / 2.628 \\
\bottomrule\end{tabular}}
\par\vspace{2pt}{\appnotesize Number of archives in which each family was selected by nested leave-one-season-out validation inside the $N$-season archive (20\% of blocks held out when $N$ = 1); validation twCRPS: mean for CSGD / GLM / MLP.}
\end{minipage}\par\vspace{\apptabskip}
\par\noindent\begin{minipage}{\linewidth}\centering
\apptabsize
\captionof{table}{Correlates of the station-level validity horizon.}\label{tab:C_tram}
\adjustbox{max width=\linewidth}{%
\begin{tabular}{lrrr}\toprule
Station attribute & $\rho$ & Perm.\ $p$ & Holm $p$ \\ \midrule
PP skill on ERA5 (validation, 0.25°) & 0.39 & 0.0101 & 0.0101 \\
PP skill at lead 1 (test seasons) & 0.54 & 0.0002 & 0.0007 \\
Elevation & 0.49 & 0.0009 & 0.0019 \\
\bottomrule\end{tabular}}
\par\vspace{2pt}{\appnotesize Spearman correlation with the validity horizon $h^*$ of PP relative to MOS-sel with $N$ = 2 at each of the 44 stations; skill: twCRPS skill score at P95 (right-censored stations enter as 10 d). Permutation $p$: 20\,000 permutations; Holm over the three attributes. The stations are not spatially independent and the correlations are descriptive.}
\end{minipage}\par\vspace{\apptabskip}
\end{minipage}\par

\section{The October--November 2020 floods}
\label{sec:app-calib}
\setcounter{table}{0}
\renewcommand{\thetable}{\thesection.\arabic{table}}
\par\noindent\begin{minipage}{\linewidth}\centering
\apptabsize
\captionof{table}{Warning statistics during the October--November 2020 floods.}\label{tab:D_e12}
\adjustbox{max width=\linewidth}{%
\begin{tabular}{lrrrrrrrrr}\toprule
Method & Lead & \multicolumn{4}{c}{$N$ = 2} & \multicolumn{4}{c}{$N$ = 8} \\
\cmidrule(lr){3-6}\cmidrule(lr){7-10}
 &  & Mean $p$ & Hit rate & False al. & Cov.\ q95 & Mean $p$ & Hit rate & False al. & Cov.\ q95 \\ \midrule
MOS-sel & 1 & 0.575 & 0.626 & 94 & 0.838 & 0.527 & 0.626 & 52 & 0.882 \\
MOS-sel & 3 & 0.432 & 0.388 & 62 & 0.782 & 0.435 & 0.435 & 42 & 0.818 \\
MOS-sel & 5 & 0.383 & 0.312 & 39 & 0.768 & 0.406 & 0.418 & 52 & 0.776 \\
MOS-sel & 7 & 0.307 & 0.050 & 13 & 0.721 & 0.385 & 0.368 & 91 & 0.753 \\
\addlinespace
PP & 1 & 0.655 & 0.732 & 86 & 0.909 & 0.655 & 0.732 & 86 & 0.909 \\
PP & 3 & 0.545 & 0.574 & 82 & 0.832 & 0.545 & 0.574 & 82 & 0.832 \\
PP & 5 & 0.549 & 0.594 & 110 & 0.832 & 0.549 & 0.594 & 110 & 0.832 \\
PP & 7 & 0.559 & 0.612 & 191 & 0.794 & 0.559 & 0.612 & 191 & 0.794 \\
\addlinespace
PP-FT & 1 & 0.617 & 0.691 & 69 & 0.912 & 0.510 & 0.553 & 39 & 0.909 \\
PP-FT & 3 & 0.517 & 0.538 & 71 & 0.829 & 0.428 & 0.412 & 44 & 0.832 \\
PP-FT & 5 & 0.519 & 0.553 & 98 & 0.815 & 0.408 & 0.394 & 53 & 0.818 \\
PP-FT & 7 & 0.531 & 0.577 & 182 & 0.785 & 0.404 & 0.371 & 95 & 0.765 \\
\addlinespace
Blend & 1 & 0.646 & 0.732 & 85 & 0.909 & 0.634 & 0.727 & 84 & 0.909 \\
Blend & 3 & 0.545 & 0.574 & 82 & 0.832 & 0.515 & 0.547 & 70 & 0.847 \\
Blend & 5 & 0.536 & 0.588 & 105 & 0.815 & 0.508 & 0.556 & 97 & 0.821 \\
Blend & 7 & 0.474 & 0.488 & 152 & 0.797 & 0.421 & 0.432 & 115 & 0.773 \\
\bottomrule\end{tabular}}
\par\vspace{2pt}{\appnotesize 1 October -- 20 November 2020, 44 stations, 340 station-days above the station P95. Mean $p$: mean predicted exceedance probability on those station-days; hit rate: share of them with probability above 0.5; false alarms: station-days without exceedance but with probability above 0.5; cov.\ q95: share of exceedance days with the observation below the predicted 95th percentile. PP does not depend on $N$.}
\end{minipage}\par\vspace{\apptabskip}

\par\noindent\begin{minipage}{\linewidth}\centering
\apptabsize
\captionof{table}{Discrimination and economic value during the October--November 2020 floods.}\label{tab:D_value}
\adjustbox{max width=\linewidth}{%
\begin{tabular}{llrrrrrrrrrr}\toprule
Lead & Method & \multicolumn{5}{c}{$N$ = 2} & \multicolumn{5}{c}{$N$ = 8} \\
\cmidrule(lr){3-7}\cmidrule(lr){8-12}
 &  & AUC & $V_{0.05}$ & $V_{0.1}$ & $V_{0.2}$ & $V_{0.5}$ & AUC & $V_{0.05}$ & $V_{0.1}$ & $V_{0.2}$ & $V_{0.5}$ \\ \midrule
3 & PP & \textbf{0.927} & 0.52 & 0.64 & \textbf{0.67} & 0.34 & 0.927 & 0.52 & 0.64 & \textbf{0.67} & 0.34 \\
3 & MOS-sel & 0.900 & 0.48 & 0.56 & 0.57 & 0.24 & 0.929 & \textbf{0.57} & 0.63 & 0.65 & \textbf{0.37} \\
3 & PP-FT & 0.927 & \textbf{0.54} & \textbf{0.64} & 0.64 & \textbf{0.34} & 0.929 & 0.55 & 0.64 & 0.64 & 0.35 \\
3 & Blend & 0.927 & 0.52 & 0.64 & 0.67 & 0.34 & \textbf{0.931} & 0.54 & \textbf{0.64} & 0.67 & 0.34 \\
\addlinespace
6 & PP & 0.887 & 0.45 & 0.52 & \textbf{0.55} & 0.19 & 0.887 & 0.45 & 0.52 & \textbf{0.55} & 0.19 \\
6 & MOS-sel & 0.865 & 0.41 & 0.50 & 0.46 & 0.15 & 0.882 & \textbf{0.47} & \textbf{0.53} & 0.50 & \textbf{0.21} \\
6 & PP-FT & 0.887 & \textbf{0.47} & 0.53 & 0.54 & \textbf{0.19} & 0.884 & 0.45 & 0.53 & 0.51 & 0.17 \\
6 & Blend & \textbf{0.888} & 0.45 & \textbf{0.54} & 0.55 & 0.19 & \textbf{0.889} & 0.47 & 0.52 & 0.53 & 0.19 \\
\addlinespace
7 & PP & 0.874 & 0.48 & 0.50 & 0.52 & 0.07 & \textbf{0.874} & \textbf{0.48} & 0.50 & \textbf{0.52} & 0.07 \\
7 & MOS-sel & 0.862 & 0.39 & 0.49 & 0.47 & \textbf{0.13} & 0.868 & 0.43 & \textbf{0.51} & 0.48 & \textbf{0.12} \\
7 & PP-FT & 0.875 & 0.46 & 0.49 & 0.51 & 0.12 & 0.873 & 0.45 & 0.51 & 0.51 & 0.10 \\
7 & Blend & \textbf{0.877} & \textbf{0.50} & \textbf{0.54} & \textbf{0.53} & 0.07 & 0.872 & 0.43 & 0.51 & 0.50 & 0.10 \\
\addlinespace
9 & PP & 0.811 & 0.23 & 0.41 & 0.42 & 0.00 & 0.811 & 0.23 & 0.41 & \textbf{0.42} & 0.00 \\
9 & MOS-sel & 0.779 & 0.12 & 0.29 & 0.34 & \textbf{0.01} & 0.815 & 0.25 & 0.41 & 0.42 & \textbf{0.00} \\
9 & PP-FT & 0.812 & \textbf{0.26} & 0.43 & 0.42 & 0.00 & \textbf{0.819} & \textbf{0.28} & \textbf{0.43} & 0.41 & 0.00 \\
9 & Blend & \textbf{0.815} & 0.23 & \textbf{0.46} & \textbf{0.45} & 0.00 & 0.816 & 0.26 & 0.42 & 0.41 & 0.00 \\
\bottomrule\end{tabular}}
\par\vspace{2pt}{\appnotesize Bold: highest value within each ($N$, lead) block; PP does not depend on $N$. AUC: area under the ROC curve for the exceedance event. $V_{c}$: relative economic value for a user with cost--loss ratio $c$, maximised over the probability threshold within the period (in-sample), with the exceedance frequency of the period itself (0.151) as the reference, so that the values are not comparable with climatological-reference values.}
\end{minipage}\par\vspace{\apptabskip}

\end{document}